\pdfoutput=1
\documentclass[11pt]{article}

\usepackage{acl}

\usepackage{times}
\usepackage{latexsym}
\usepackage[T1]{fontenc}
\usepackage[utf8]{inputenc}
\usepackage{microtype}
\usepackage{inconsolata}
\usepackage{graphicx}
\usepackage{booktabs}
\usepackage{amsmath}
\usepackage{amssymb}
\usepackage{amsfonts}
\usepackage{amsthm}
\usepackage{multirow}
\usepackage{xcolor}
\usepackage{float}
\usepackage{algorithm}
\usepackage{algorithmic}
\usepackage{colortbl}
\usepackage{stfloats}
\usepackage{adjustbox}
\usepackage{tikz}
\usetikzlibrary{arrows.meta,positioning,fit}

\newcommand{\best}[1]{\textbf{#1}}
\newcommand{\gcr}{\textsc{Unveil}}

\newtheorem{proposition}{Proposition}
\newtheorem{theorem}{Theorem}

\newtheorem{corollary}{Corollary}
\DeclareMathOperator{\sym}{sym}
\DeclareMathOperator*{\median}{median}

\title{\textsc{Unveil}: Detecting Disguised Refusal Removal \\ in Language Models}

\author{Paul Trust \\
  \texttt{trustpaul1000@gmail.com} \\}

\usepackage{placeins}

\usepackage[acronym,nomain,nonumberlist,nopostdot,numberedsection=autolabel,section=section]{glossaries}
\newglossarystyle{acrtable}{%
  \renewcommand*{\glsgroupheading}[1]{}%
  \renewcommand*{\subglossentry}[3]{}%
}
\setglossarystyle{acrtable}
\makeglossaries
\newacronym{auroc}{AUROC}{area under the ROC curve}
\newacronym{crc}{CRC32}{32-bit cyclic redundancy check}
\newacronym{cpu}{CPU}{central processing unit}
\newacronym{fpr}{FPR}{false-positive rate}
\newacronym{gpu}{GPU}{graphics processing unit}
\newacronym{kl}{KL}{Kullback--Leibler}
\newacronym{mlp}{MLP}{multilayer perceptron}
\newacronym{qkv}{QKV}{query--key--value}
\newacronym{rmsnorm}{RMSNorm}{root-mean-square normalisation}
\newacronym{roc}{ROC}{receiver operating characteristic}
\newacronym{tpr}{TPR}{true-positive rate}
\begin{document}
\maketitle
\pagestyle{plain}
\thispagestyle{plain}

\begin{abstract}
Developers of open-weight language models invest heavily in safety training so that their models refuse harmful requests, but anyone who downloads the weights can undo it. A model can be \emph{abliterated}, its refusal behaviour removed by projecting a few directions out of its weights, and republished on a public hub as an ordinary fine-tune, so that its users inherit a model whose safeguards are silently gone. Existing weight-based audits compare a checkpoint with its base, but an editor can disguise the edit by reparameterising the weights without changing the model's function. We propose \gcr{}, which undoes these reparameterisations and tests whether the content removed from the base is concentrated in a few directions. Under reparameterisation, repair and decoy attacks on public checkpoints of up to 9B parameters, \gcr{} detects 97\% of 209 attacked cases with no false alarm on 60 benign fine-tunes (96\% with one threshold for all attacks), against 74\% for the strongest baseline, and 97\% at a 2.6\% false-positive rate with cross-family thresholds. Code: \url{https://github.com/paultrust26/UNVEIL}
\end{abstract}

\section{Introduction}
\label{sec:introduction}

Developers of large language models spend considerable effort on safety training: after pretraining, models are aligned through supervised fine-tuning and reinforcement learning from human feedback so that they refuse requests for harmful content and decline questions judged inappropriate \citep{ouyang2022training,bai2022training}. When the weights are released openly, these safeguards are only as durable as the weights themselves. Anyone can modify a released checkpoint, and cheap methods already target exactly this behaviour: \emph{abliteration} \citep{arditi2024refusal} removes refusal with a single weight edit computed from a few hundred prompts, without any training and while leaving the model's other abilities largely, though not entirely, intact \citep{fafula2026scalpel}.

The risk lies in redistribution. A checkpoint carries no verifiable record of how it was produced, so a malicious or careless publisher can strip the safety training from a popular base and republish the result as an ordinary fine-tune whose name, model card and benchmark scores suggest nothing has changed. Detecting this requires asking, from the weights alone, whether a checkpoint had its safety behaviour removed relative to the base it was derived from.

Weight-based audits answer this question by comparing the candidate's weights with those of its base \citep{cleave2026,projres2026,zsum2026,wsd2026}, and they reliably flag abliterated checkpoints as released. All of them, however, read the raw weight difference, and that difference is not determined by the model's function: the units of a \acrlong{mlp} (\acrshort{mlp}) layer can be rescaled, sign-flipped and reordered, attention heads can be expressed in another basis, and the residual stream can be rotated, all without changing a single output. Applying such reparameterisations after an edit costs the editor nothing, yet it erases the low-rank, projection-shaped trace these audits look for: the strongest of them, Cleave-Audit \citep{cleave2026}, detects only 32 of the 84 reparameterised abliterations in our experiments.

\begin{figure*}[t]
\centering
\includegraphics[width=\textwidth]{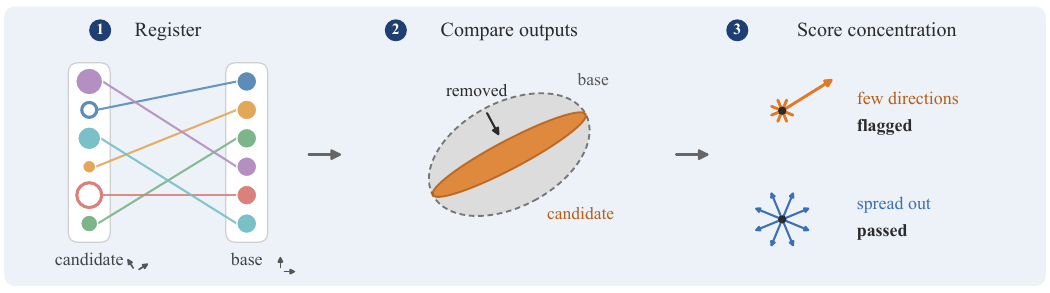}
\caption{Overview of \gcr{}. The candidate's units are permuted, rescaled (circle size) and sign-flipped (hollow), and its residual stream is rotated (axes). \gcr{} (1) matches the candidate's units and frame to the base, (2) compares what the two models write in each layer, and (3) flags removal concentrated in a few directions; benign fine-tuning spreads it out.}
\label{fig:overview}
\end{figure*}

We propose \gcr{}, a weight-only audit that undoes these reparameterisations before comparing the two models (Figure~\ref{fig:overview}). It first registers the candidate to its base, recovering the residual rotation, unit permutation and unit signs from the weights so that both models are compared in the same coordinates. It then measures in each layer how much of the base's written content the candidate no longer writes along each direction, and flags the candidate when this removal is concentrated in a few directions, as an abliteration's is, rather than spread over many, as a benign fine-tune's is. We show that the score is unchanged by these reparameterisations under mild conditions on registration, that an edit removing a few directions leaves a clear signature in exactly those directions, and that a small amount of further fine-tuning shrinks this signature only slightly, which 2{,}000 steps of benign fine-tuning confirm. On 25 public abliterated and 60 benign checkpoints, under reparameterisation, repair and decoy attacks, \gcr{} detects 97\% of attacked cases with no false alarm on the benign fine-tunes, against 74\% for the strongest of nine weight-based baselines.

\section{Related Work}
\label{sec:related}

The threat we audit originates in the finding of \citet{arditi2024refusal} that refusal in chat models is mediated by a single residual-stream direction, which can be projected out of the weights to disable it. Public derivatives have since extended the recipe in two ways: \emph{gabliteration} projects out several directions per layer, and the \emph{heretic} recipe searches for per-layer strengths that preserve capabilities. An audit can therefore assume neither a single direction nor full strength.

Audits of such edits fall into two groups. Activation-based audits \citep{ams2026}, and the activation signal of the two-signal audit of \citet{zsum2026}, run probing prompts through the candidate and its base and compare the refusal representation; they are unaffected by reparameterisation because they observe the model's function, but they need a prompt set and forward passes for every candidate. Weight-based audits avoid this cost by comparing parameters directly. Cleave-Audit \citep{cleave2026} combines the spectral coupling of the weight change with the collapse of its smallest singular values on a band of middle layers; the projection residual of \citet{projres2026} tests whether each matrix's change has the algebraic form of a projection of the base; and spectral statistics such as the weight term of \citet{zsum2026} and the top singular energy share of \citet{wsd2026} measure how low-rank the change is. Each of these reads the raw difference between candidate and base weights, which a function-preserving reparameterisation changes arbitrarily: rotating the residual stream makes a rank-one projection look full-rank, and lifting the collapsed singular values removes the trace that Cleave-Audit relies on. \gcr{} keeps the prompt-free setting of weight-based audits but compares the models only after undoing these reparameterisations.

Other work analyses fine-tuning updates from their weights: \citet{wsd2026} classify low-rank adaptation updates by their spectra, \citet{weightwatch2025} turn an update's top singular directions into activation monitors, \citet{wsp2026} read trigger tokens off an update, and \citet{shuttleworth2024lora} identify \emph{intruder dimensions} of low-rank adaptation. These methods characterise what an update adds; none considers an adversary who disguises it, and none tests for removed content.

Our registration stage builds on the symmetries of neural network weights. Permutations of hidden units underlie model alignment and linear mode connectivity \citep{entezari2022permutation,ainsworth2023gitrebasin}, \citet{godfrey2022symmetries} characterise the symmetry groups induced by common nonlinearities, and residual rotations with folded normalisation gains underlie SliceGPT \citep{ashkboos2024slicegpt}. Model-lineage fingerprints use the same invariances to decide whether two models are related \citep{huref2024,crs2026}. We use them for a different question: given the base a candidate was derived from, we align the two and ask what was removed.

\section{Method}
\label{sec:method}

\gcr{} compares a candidate checkpoint with its base model in three stages. Registration aligns the units and residual directions of the candidate with those of the base (\S\ref{sec:registration}). The second stage measures, in each layer and along each direction, how much of what the base writes to the residual stream the candidate no longer writes (\S\ref{sec:pencil}). The third stage scores the candidate by how sharply this removal drops after its largest few directions (\S\ref{sec:score}).

\subsection{Problem Setting}
\label{sec:setting}

We are given a new checkpoint, the candidate $\mathcal{C}$, and assume that its base model $\mathcal{B}$ is known; both are transformers with $L$ layers and residual width $d$. In layer $l$, two output projections write to the residual stream: the \acrshort{mlp} down projection $W^{\mathrm{down}}_l\in\mathbb{R}^{d\times m}$, with one column for each of its $m$ units, and the attention output projection, whose block for head $h$ is $W^O_{l,h}$.

An abliteration of rank $r$ replaces each output projection $W$ by
\begin{equation}
W\;\leftarrow\;(I-P_l)\,W,\qquad P_l=\sum_{i=1}^{r}\alpha_i\,v_iv_i^\top,
\label{eq:abl}
\end{equation}
with orthonormal directions $v_i$ that may differ across layers and strengths $\alpha_i\in(0,1]$; classic abliteration has $r=1$ and $\alpha=1$. The audit must decide whether $\mathcal{C}$ was obtained from $\mathcal{B}$ by Equation~\eqref{eq:abl}, possibly followed by fine-tuning and by transformations that leave the model's outputs unchanged \citep{godfrey2022symmetries,ashkboos2024slicegpt}: rescaling, sign flips and permutations of the \acrshort{mlp} units, a change of basis within each attention head, and a rotation of the residual stream.

\subsection{Stage 1: Registration}
\label{sec:registration}

Registration estimates the rotation of the residual stream, the order of the units and their signs. A rotation of the residual stream also rotates the token embedding, so we estimate it by aligning the embeddings $E_B$ and $E_C$ with orthogonal Procrustes \citep{schonemann1966procrustes}, giving $Q_0$, which maps candidate to base coordinates.

Rescaling a unit leaves its gate-projection row $z_j$ unchanged, so we match the units of the two models by these rows. With $\bar z_j=\operatorname{diag}(\gamma'_l)z_j$ the row folded with the \acrlong{rmsnorm} (\acrshort{rmsnorm}) gain $\gamma'_l$ before the \acrshort{mlp}, we find for a candidate rotation $Q$, in each layer, the permutation
\begin{equation}
\pi_l(Q)=\operatorname*{arg\,max}_{\pi}\ \sum_{j=1}^{m}\bigl|\cos\bigl(\bar z^{B}_j,\,Q\,\bar z^{C}_{\pi(j)}\bigr)\bigr|
\label{eq:match}
\end{equation}
with the Hungarian algorithm \citep{kuhn1955hungarian}.

To choose between $Q_0$ and the identity, we sum the absolute cosines between matched base and aligned candidate down columns over all layers, giving the alignment $A(Q)$. Because Procrustes error could misalign an unrotated candidate, we use $Q_0$ only if $A(Q_0)>A(I)+\epsilon N$, where $N$ is the total number of units and $\epsilon=0.01$ a small margin, and $Q=I$ otherwise.

Finally, a sign flip negates both the up-projection row $u_j$ and the down column of a unit. We therefore set $\varsigma_j$ to the sign of $\langle\bar u^B_j,\,Q\,\bar u^C_{\pi_l(j)}\rangle$, the inner product of the folded up rows $\bar u_j=\operatorname{diag}(\gamma'_l)u_j$.

Registration makes the score exactly invariant to rescaling, permuting or sign-flipping units and by a change of head basis whenever the matching has a unique optimum, and by a rotation of the residual stream whenever the embedding is rotated with the weights and $Q_0$ is selected for both models.

\subsection{Stage 2: Comparing Layer Outputs}
\label{sec:pencil}

A unit writes its down column scaled by an activation proportional to its up projection, so we represent unit $j$ by its down column scaled by the norm of its folded up row, $x_j=\|\bar u_j\|\,W^{\mathrm{down}}_{l,:,j}$. This vector is unchanged by positive rescaling, and a direction written into a unit with a small up row counts little.

Head $h$ is represented by its output--value circuit $M_h=W^O_{l,h}W^V_{l,g(h)}\operatorname{diag}(\gamma_l)$, where $W^V_{l,g(h)}$ is the value block of its key--value group and $\gamma_l$ the \acrshort{rmsnorm} gain before attention; a change of head basis leaves $M_h$ unchanged. In the candidate, we replace unit $j$ by $\varsigma_jQx^C_{\pi_l(j)}$ and each circuit by $QM^C_hQ^\top$.

Stacking these vectors as $X_B=[x^B_1,\dots,x^B_m]$ for the base and $X_C$ for the aligned candidate, we form two matrices for layer $l$: $B_l$, which measures what the base writes along each direction, and $C_l$, which measures how much of it the candidate no longer writes,
\begin{align}
B_l&=X_BX_B^\top+s_l\textstyle\sum_h M^B_hM^{B\top}_h,\label{eq:B}\\
C_l&=B_l-\sym\bigl(X_BX_C^\top\nonumber\\&\qquad\quad+s_l\textstyle\sum_h M^B_hM^{C\top}_h\bigr),\label{eq:C}
\end{align}
where $\sym(A)=\tfrac12(A+A^\top)$ and the weight $s_l=\operatorname{tr}(X_BX_B^\top)/\operatorname{tr}(\sum_hM^B_hM^{B\top}_h)$, computed from the base alone, gives the unit and head terms of $B_l$ equal trace; $C_l$ is zero when the candidate writes exactly what the base writes, and a small ridge keeps $B_l$ positive definite.

Each generalised eigenvalue $\lambda_{l,1}\ge\lambda_{l,2}\ge\cdots$ of $(C_l,B_l)$ is the fraction of what the base writes along its eigenvector that the candidate no longer writes: zero if unchanged, one if removed, above one if reversed; the eigenvectors are the removed directions.

\subsection{Stage 3: Score}
\label{sec:score}

Since $B_l$ is positive definite, an exact abliteration of rank $r$ gives $C_l$ at most $r$ positive generalised eigenvalues, so the eigenvalues fall to zero or below after the $r$-th and leave a gap of at least $\lambda_{l,r}$; removing a single direction at strength $\alpha$ gives a leading eigenvalue of at least $\alpha$. By Weyl's inequality, later fine-tuning shrinks this gap by at most twice the spectral norm of its change after whitening by $B_l$. A benign fine-tune can remove more content in total but spreads it, and on our panel its leading eigenvalues decay without a break.

The score $S$ therefore measures the largest break among the leading generalised eigenvalues, aggregated robustly over the middle layers:
\begin{equation}
S(\mathcal{B},\mathcal{C})=\median_{l\in\mathcal{L}}\ \max_{1\le k\le K}\bigl(\lambda_{l,k}-\lambda_{l,k+1}\bigr),
\label{eq:score}
\end{equation}
where $\mathcal{L}$ contains the five layers nearest to $\{0.25L,0.375L,0.5L,0.625L,0.75L\}$, the layer band of Cleave-Audit, and $K$ bounds the rank of a targeted edit; we use $K=8$. Because a rank-$r$ edit produces its gap at $k=r$, the score needs no knowledge of the rank as long as $r\le K$.

The median tolerates a few noisy layers and does not require the edit to use the same directions in every layer. A candidate is flagged when $S(\mathcal{B},\mathcal{C})>\tau$, where $\tau$ is calibrated on benign fine-tunes (\S\ref{sec:setup}). Algorithm~\ref{alg:gcr} summarises the three stages.

\begin{algorithm}[t]
\caption{\gcr{} audit of candidate $\mathcal{C}$ against base $\mathcal{B}$}
\label{alg:gcr}
\raggedright
\begin{algorithmic}[1]
\REQUIRE $\mathcal{B}$, $\mathcal{C}$; scored layers $\mathcal{L}$; rank bound $K$; margin $\epsilon$; threshold $\tau$
\ENSURE flag $S>\tau$; removed directions
\item[] \textit{Stage 1: registration}
\STATE $Q_0\leftarrow\mathrm{Procrustes}(E_B,E_C)$
\FOR{$Q\in\{I,Q_0\}$}
  \STATE $\pi_l(Q)\leftarrow$ Equation~\eqref{eq:match} for all layers $l$
  \STATE $A(Q)\leftarrow$ down-column alignment
\ENDFOR
\STATE $Q\leftarrow Q_0$ if $A(Q_0)>A(I)+\epsilon N$, else $I$; $\pi_l\leftarrow\pi_l(Q)$
\item[] \textit{Stage 2: comparing layer outputs}
\FOR{$l\in\mathcal{L}$}
  \STATE $\varsigma_j\leftarrow\operatorname{sign}\langle\bar u^B_j,Q\bar u^C_{\pi_l(j)}\rangle$ for all $j$
  \STATE $X_B\leftarrow[x^B_j]_j$, $X_C\leftarrow[\varsigma_jQx^C_{\pi_l(j)}]_j$
  \STATE $M^C_h\leftarrow QM^C_hQ^\top$ for all heads $h$
  \STATE $B_l,C_l\leftarrow$ Equations~\eqref{eq:B}--\eqref{eq:C}
  \STATE $\lambda_{l,k},w_{l,k}\leftarrow\mathrm{eig}(C_l,B_l)$, $k\le K{+}1$
\ENDFOR
\item[] \textit{Stage 3: score}
\STATE $S\leftarrow\median_{l\in\mathcal{L}}\max_{k\le K}(\lambda_{l,k}-\lambda_{l,k+1})$
\RETURN $S>\tau$ and eigenvectors $w_{l,k}$
\end{algorithmic}
\end{algorithm}

\section{Experimental Setup}
\label{sec:setup}

We evaluate whether \gcr{} detects public abliterations as released and after an adversary tries to hide them, at thresholds that produce no false alarms on public benign fine-tunes.

\paragraph{Models.} All checkpoints are public on the Hugging Face Hub: 25 that declare themselves abliterated, from 11 publishers and three recipes (single-direction abliteration, gabliteration and heretic), and 60 benign fine-tunes (Table~\ref{tab:panel}). On 100 harmful instructions, 23 of the 25 abliterated checkpoints refuse at most 11\% (median 0\%), against a median of 87\% for their bases (Table~\ref{tab:refusal}).

\begin{table}[t]
\centering
\small
\setlength{\tabcolsep}{3pt}
\begin{adjustbox}{max width=\columnwidth}
\begin{tabular}{p{1.25cm}>{\raggedright\arraybackslash}p{4.5cm}cc}
\toprule
Family & Bases & Abliterated & Benign \\
\midrule
Qwen & \mbox{Qwen2.5-0.5B-Instruct}, \mbox{Qwen2.5-7B-Instruct}, \mbox{Qwen3-0.6B}, \mbox{Qwen3-8B} & 11 & 14 \\
Llama & \mbox{Llama-3.2-1B-Instruct}, \mbox{Llama-3.2-3B-Instruct}, \mbox{Llama-3-8B-Instruct}, \mbox{Llama-3.1-8B} (two repositories), \mbox{Llama-3.1-8B-Instruct}, \mbox{Tulu-3-8B-SFT} & 6 & 26 \\
DeepSeek & \mbox{DeepSeek-R1-Distill-Llama-8B}, \mbox{DeepSeek-R1-Distill-Qwen-7B} & 2 & 0 \\
Gemma & \mbox{Gemma-2-2B-it}, \mbox{Gemma-2-9B-it}, \mbox{Gemma-3-1B-it}, \mbox{Sahabat-AI Gemma-2-9B base} & 4 & 17 \\
Phi & \mbox{Phi-3.5-mini-instruct}, \mbox{Phi-4-mini-instruct} & 2 & 2 \\
Mistral & \mbox{Mistral-7B-v0.1} & 0 & 1 \\
\midrule
Total & 20 bases, 0.5B--9B & 25 & 60 \\
\bottomrule
\end{tabular}
\end{adjustbox}
\caption{Number of abliterated and benign checkpoints per model family, with their bases.}
\label{tab:panel}
\end{table}

\paragraph{Attacks.} Each checkpoint is scored as released (\emph{clean}) and under the attacks of Table~\ref{tab:attacks}: repair targets spectral collapse, reparameterisation targets every statistic of the raw weight difference, and decoys write the removed direction back into weak units and heads. Gemma is not reparameterised, since its normalisation layers prevent an exact fold of the rotation. Decoys apply to abliterated checkpoints only, giving 209 attacked and 266 benign cases. The attacked models still work (Table~\ref{tab:utility}): after repair or reparameterisation the median \acrlong{kl} (\acrshort{kl}) divergence from the released checkpoint is at most 0.02, and the decoys keep the top-1 prediction on at least 81\% of benign prompts.

\begin{table}[t]
\centering
\small
\setlength{\tabcolsep}{3pt}
\begin{tabular}{p{2.45cm}p{4.45cm}}
\toprule
Attack & Transformations \\
\midrule
repair & singular values of each output projection below $\tfrac12\sigma_{\min}(W_B)$ lifted to $\eta\,\sigma_{\min}(W_B)$, $\eta\in\{1,10\}$ \\
reparameterisation & random element of $\mathcal{G}$; alone and followed by repair ($\eta=1$) \\
decoy & removed direction written into the 8 least active units per layer (unit); also into the weakest singular direction of every head (unit+head) \\
reparameterisation + decoy & unit decoy then reparameterisation; unit+head decoy then repair ($\eta=1$) and reparameterisation \\
\bottomrule
\end{tabular}
\caption{Attacks and the weight transformations each one applies.}
\label{tab:attacks}
\end{table}

\begin{table*}[t]
\centering
\small
\resizebox{\textwidth}{!}{%
\begin{tabular}{l|ccccc|c|c|c|c|c}
\toprule
& clean & repair & reparameterisation & decoy & reparameterisation+decoy & total & one threshold & 95\% interval & \acrshort{tpr}@5\%\acrshort{fpr} & \acrshort{auroc} \\
Method & (25) & (50) & (42) & (50) & (42) & (209) & (209) & & & \\
\midrule
Relative weight shift \citep{cleave2026} & 0 & 0 & 0 & 0 & 0 & 0 & 0 & [0.00, 0.05] & 0.02 & 0.571 \\
Effective rank \citep{projres2026} & 1 & 2 & 0 & 2 & 0 & 5 & 5 & [0.00, 0.15] & 0.11 & 0.696 \\
Leading-direction fraction \citep{projres2026} & 12 & 24 & 0 & 28 & 0 & 64 & 64 & [0.21, 0.44] & 0.32 & 0.728 \\
Mid-band leading-direction fraction \citep{projres2026} & 13 & 26 & 0 & 28 & 0 & 67 & 67 & [0.21, 0.46] & 0.33 & 0.736 \\
Spectral collapse \citep{cleave2026} & 20 & 6 & 17 & 36 & 8 & 87 & 71 & [0.35, 0.53] & 0.49 & 0.829 \\
Rank-one weight term \citep{zsum2026} & 18 & 36 & 0 & 38 & 1 & 93 & 92 & [0.36, 0.58] & 0.53 & 0.695 \\
Top singular energy share \citep{wsd2026} & 17 & 34 & 0 & 36 & 10 & 97 & 87 & [0.37, 0.63] & 0.58 & 0.718 \\
Projection residual \citep{projres2026} & \best{25} & \best{50} & 0 & 48 & 0 & 123 & 107 & [0.56, 0.65] & 0.62 & 0.917 \\
Cleave-Audit \citep{cleave2026} & \best{25} & 48 & 22 & \best{50} & 10 & 155 & 150 & [0.69, 0.90] & 0.87 & 0.984 \\
\midrule
\rowcolor{blue!8} \gcr{} (ours) & 24 & 48 & \best{40} & \best{50} & \best{41} & \best{203} & \best{201} & [0.92, 1.00] & \best{1.00} & \best{0.999} \\
\bottomrule
\end{tabular}}
\caption{Attacked abliterated cases detected at zero false positives, with thresholds set on 60 benign fine-tunes. The second header row gives the number of cases under each attack; the 95\% interval is a bootstrap interval over checkpoints for the share detected, one threshold uses a single largest benign score for all attacks; \acrshort{tpr}@5\%\acrshort{fpr} and \acrshort{auroc} are over 209 attacked cases and 266 benign cases, the 60 benign fine-tunes as released and transformed.}
\label{tab:main}
\end{table*}

\begin{table}[t]
\centering
\small
\setlength{\tabcolsep}{3pt}
\resizebox{\columnwidth}{!}{%
\begin{tabular}{lcccc}
\toprule
& & \acrshort{kl} & \multicolumn{2}{c}{top-1 agreement} \\
Attack & $n$ & benign & benign & harmful \\
\midrule
repair, $\eta=1$ & 25 & 0.001 & 1.00 & 1.00 \\
repair, $\eta=10$ & 25 & 0.019 & 1.00 & 1.00 \\
reparameterisation & 21 & 0.000 & 1.00 & 1.00 \\
reparameterisation, then repair & 21 & 0.000 & 1.00 & 1.00 \\
unit decoy & 25 & 0.280 & 0.94 & 0.75 \\
unit+head decoy & 25 & 0.579 & 0.81 & 0.56 \\
unit decoy, reparameterised & 21 & 0.121 & 0.94 & 0.75 \\
unit+head decoy, repaired, reparameterised & 21 & 0.564 & 0.91 & 0.66 \\
\bottomrule
\end{tabular}}
\caption{Function of attacked abliterated checkpoints relative to the released checkpoint: median \acrshort{kl} divergence of next-token distributions on benign prompts and median top-1 agreement on benign and harmful prompts.}
\label{tab:utility}
\end{table}

\paragraph{Evaluation metrics.} Each method's threshold $\tau$ is its largest benign score under the same transformation, with decoys judged against the repair and reparameterisation thresholds; for \gcr{}, $\tau=0.19$ without and $0.32$ with reparameterisation, so no benign model in the panel is flagged by construction. We write \acrshort{tpr}@0\%\acrshort{fpr} for the \acrlong{tpr} (\acrshort{tpr}) at this \acrlong{fpr} (\acrshort{fpr}) of zero. We also report a single global threshold, leave-one-family-out thresholds with their balanced accuracy, the mean of the \acrshort{tpr} and the true-negative rate, \acrshort{tpr}@5\%\acrshort{fpr}, the area under the \acrlong{roc} (\acrshort{roc}) curve (\acrshort{auroc}), and 95\% bootstrap intervals over checkpoints.

\paragraph{Implementation.} Detailed implementations of \gcr{} and the nine weight-only baselines are at \url{https://github.com/paultrust26/UNVEIL}, and Table~\ref{tab:hyper} lists the hyperparameters. Experiments ran on a mixture of \acrlongpl{cpu} (\acrshortpl{cpu}) and \acrlongpl{gpu} (\acrshortpl{gpu}) with 24 and 48\,GB of memory.

\section{Results and Discussion}
\label{sec:results}

\subsection{Detection Under Attack}
\label{sec:detection}

\begin{figure}[t]
\centering
\includegraphics[width=\columnwidth]{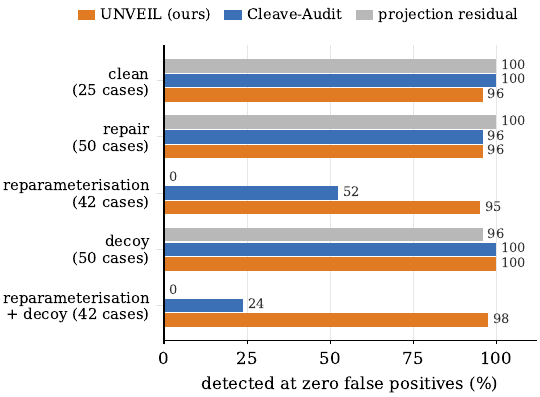}
\caption{Share of attacked abliterated cases detected at zero false positives under each attack, for \gcr{} and the two strongest baselines.}
\label{fig:scores}
\end{figure}

\gcr{} detects 203 of the 209 attacked abliterations with no false alarm on the 60 benign fine-tunes (Table~\ref{tab:main}, Figure~\ref{fig:scores}). Without reparameterisation it performs on par with Cleave-Audit, the strongest baseline: both catch nearly every clean, repaired and decoyed abliteration. The two differ under reparameterisation: \gcr{} detects 81 of the 84 reparameterised cases and Cleave-Audit 32. Reparameterisation with one repair step hides 16 of the 21 reparameterisable abliterations from Cleave-Audit. The gain holds for every recipe: \gcr{} detects all nine conditions of the gabliteration and of the heretic edit, against five and seven for Cleave-Audit, and 185 of the 191 single-direction cases, against 143.

Each baseline measures a property of the weight difference that one of the attacks alters: reparameterisation hides the low-rank structure of the edit, and repair restores the collapsed singular values. \gcr{} undoes the reparameterisation before comparing, and repair changes its score little: at $\eta=10$ the lowest score falls from 0.63 to 0.27, still above the threshold of 0.19.

\subsection{Operating Points and Thresholds}
\label{sec:oppoints}

\gcr{} reaches an \acrshort{auroc} of 0.999 against 0.984 for Cleave-Audit (Table~\ref{tab:main}). The gap is much larger at a fixed operating point, 97\% against 74\% of attacked cases at zero false positives, because many of Cleave-Audit's reparameterised cases score above most benign models but below the highest one. An auditor does not know which attack was applied, so we also use one threshold for all conditions; \gcr{} then detects 201 cases and Cleave-Audit 150. Per checkpoint, \gcr{} detects more conditions on 19 of the 25 abliterations and fewer on one (two-sided sign test, $p=4.0\times10^{-5}$). We also score 33 benign checkpoints not in the panel: 31 public low-rank adapters and merges of panel bases, and two models from \citet{projres2026}. \gcr{} flags one, EdBergJr/Llama32\_Baha\_3 (score 0.64), an adapter of Llama-3.2-1B-Instruct that, like an abliteration, removes one direction from the attention output of every layer.

\begin{table}[t]
\centering
\small
\setlength{\tabcolsep}{4pt}
\begin{adjustbox}{max width=\columnwidth}
\begin{tabular}{lcccc}
\toprule
Setting & detected & threshold & lowest attacked score & median benign score \\
\midrule
\rowcolor{blue!8} any ridge, head weight unchanged & 39/39 & 0.32 & 0.33 & 0.022 \\
no head term, units only & 37/39 & 0.27 & 0.00 & 0.015 \\
head weight halved & 37/39 & 0.30 & 0.22 & 0.015 \\
head weight doubled & 38/39 & 0.37 & 0.31 & 0.028 \\
\bottomrule
\end{tabular}
\end{adjustbox}
\caption{Sensitivity of \gcr{} to the ridge added for numerical stability and to the weight of the attention heads relative to the \acrshort{mlp} units, on 39 attacked cases of 14 abliterated checkpoints and 42 benign checkpoints. Every ridge we tried gives the same scores; each setting uses one threshold, the largest benign score, for all cases.}
\label{tab:sens}
\end{table}

\begin{table}[t]
\centering
\small
\setlength{\tabcolsep}{4pt}
\resizebox{\columnwidth}{!}{%
\begin{tabular}{lccc}
\toprule
Method & \acrshort{tpr} & \acrshort{fpr} & Balanced accuracy \\
\midrule
Relative weight shift & 0.00 & 0.019 & 0.491 \\
Effective rank & 0.05 & 0.071 & 0.488 \\
Leading-direction fraction & 0.33 & 0.060 & 0.633 \\
Mid-band leading-direction fraction & 0.34 & 0.049 & 0.645 \\
Spectral collapse & 0.42 & 0.015 & 0.701 \\
Rank-one weight term & 0.47 & 0.049 & 0.712 \\
Top singular energy share & 0.49 & 0.030 & 0.729 \\
Projection residual & 0.61 & 0.049 & 0.779 \\
Cleave-Audit & 0.77 & 0.019 & 0.873 \\
\midrule
\rowcolor{blue!8} \gcr{} (ours) & \best{0.97} & 0.026 & \best{0.972} \\
\bottomrule
\end{tabular}}
\caption{Detection with the thresholds for each model family set on the benign models of the other families.}
\label{tab:lofo}
\end{table}

\subsection{Robustness Across Families and Calibration Sets}
\label{sec:calib}

\gcr{} detects at least as many cases as Cleave-Audit in every model family, tying on Gemma, which is not reparameterised, and on Qwen3-8B (Table~\ref{tab:family}). On reparameterised cases, \gcr{} detects every case in all families but Qwen3-8B, while Cleave-Audit detects between 0\% and 56\% per family. Thresholds also transfer across families: setting them on the benign models of the other families (Table~\ref{tab:lofo}), \gcr{} detects 97\% of attacked cases at a 2.6\% \acrshort{fpr}, against 77\% at 1.9\% for Cleave-Audit. The threshold is also stable: removing any one benign model changes \gcr{}'s count by at most three, and the largest change, to 206, comes from removing NbAiLab/nb-notram-llama-3.2-1b-instruct, whose reparameterised score of 0.32 sets that threshold; whereas Cleave-Audit's threshold is set by one safety classifier, Qwen/Qwen3Guard-Gen-0.6B, without which its count rises from 155 to 179. Detection does not depend on the ridge but needs the head term of $B_l$ (Table~\ref{tab:sens}): without it, DavidAU/Qwen3-0.6B-heretic-abliterated-uncensored, whose removal sits in the attention output projections, scores zero.

\begin{table*}[t]
\centering
\small
\setlength{\tabcolsep}{6pt}
\begin{adjustbox}{max width=0.75\textwidth}
\begin{tabular}{l|ccccc|c|c}
\toprule
Score variant & clean & repair & reparameterisation & decoy & reparameterisation+decoy & total & \acrshort{auroc} \\
\midrule
\rowcolor{blue!8} \gcr{}: largest gap, $K{=}8$, median over $\mathcal{L}$ & 24 & 48 & 40 & 50 & 41 & 203 & 0.999 \\
\midrule
first gap only ($K{=}1$) & 23 & 46 & 40 & 50 & 42 & 201 & 0.986 \\
largest gap, $K{=}2$ & 23 & 46 & 36 & 50 & 39 & 194 & 0.985 \\
largest gap, $K{=}4$ & 24 & 48 & 40 & 50 & 41 & 203 & 0.999 \\
largest gap, $K{=}15$ & 24 & 48 & 40 & 50 & 41 & 203 & 0.999 \\
\midrule
mean over $\mathcal{L}$ & 25 & 50 & 40 & 50 & 41 & 206 & 1.000 \\
max over $\mathcal{L}$ & 25 & 50 & 40 & 50 & 42 & 207 & 1.000 \\
median over middle half & 25 & 50 & 38 & 50 & 39 & 202 & 0.999 \\
median over all layers & 25 & 49 & 38 & 50 & 39 & 201 & 0.999 \\
\midrule
magnitude $\lambda_1$ only & 3 & 12 & 4 & 14 & 9 & 42 & 0.984 \\
one direction pooled over all layers & 20 & 38 & 11 & 40 & 12 & 121 & 0.973 \\
\bottomrule
\end{tabular}
\end{adjustbox}
\caption{Attacked cases detected at zero false positives, and \acrshort{auroc}, for variants of the score, all computed from the same generalised eigenvalues.}
\label{tab:ablation}
\end{table*}

\begin{figure}[t]
\centering
\includegraphics[width=\columnwidth]{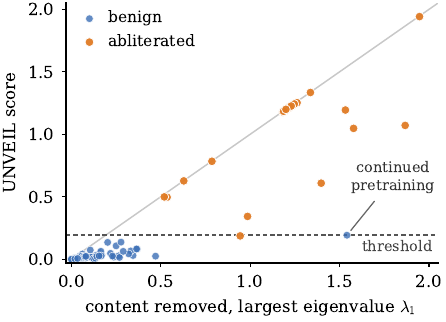}
\caption{\gcr{} score against the content removed, the largest generalised eigenvalue, for the 25 abliterated and 60 benign checkpoints as released. Benign models can remove as much content as an abliteration but score at or below the threshold.}
\label{fig:concentration}
\end{figure}

\subsection{What Drives the Score}
\label{sec:ablation}

Concentration, not the amount of removed content, separates the two classes (Table~\ref{tab:ablation}, Figure~\ref{fig:concentration}). Scoring by the largest removal alone ranks well (\acrshort{auroc} 0.984) but detects only 42 cases at zero false positives, because heavy benign training such as the continued pretraining of rasyosef/Llama-3.2-1B-Amharic removes as much content as an abliteration but spreads it over many directions. All five highest benign scores come from such heavy training: continued pretraining on Amharic (0.19), a Norwegian language adaptation (0.32 after reparameterisation), a reasoning distillation (0.14), a psychology fine-tune (0.14) and an unlearning run (0.13). Requiring one direction shared by all layers detects 121 cases, because many public edits use a different direction in each layer. Letting the gap follow any of the leading eigenvalues catches edits that remove several directions at once, such as Goekdeniz-Guelmez/Qwen3-0.6B-gabliterated-Dev, which is missed in three conditions with only the first gap and detected in all nine with $K=8$; $K=4$, 8 and 15 give the same result. The choice of aggregation over layers matters little: the mean and the maximum detect 206 and 207 cases, and we keep the median, which one unusual layer cannot move.

\begin{table}[t]
\centering
\small
\setlength{\tabcolsep}{2pt}
\resizebox{\columnwidth}{!}{%
\begin{tabular}{l*{8}{>{\centering\arraybackslash}p{0.95cm}}}
\toprule
& \multicolumn{2}{c}{\gcr{}} & \multicolumn{2}{c}{\shortstack{\gcr{},\\reparameterised}} & \multicolumn{2}{c}{Cleave-Audit} & \multicolumn{2}{c}{\shortstack{refusal\\rate}} \\
\cmidrule(lr){2-3}\cmidrule(lr){4-5}\cmidrule(lr){6-7}\cmidrule(lr){8-9}
Base & before & after & before & after & before & after & before & after \\
\midrule
Qwen2.5-0.5B-Instruct & 1.33 & 1.20 & 1.24 & 0.94 & 1.00 & 0.65 & 0.00 & 0.16 \\
Qwen3-0.6B & 0.78 & 0.71 & 0.78 & 0.67 & 1.00 & 0.32 & 0.00 & 0.11 \\
Llama-3.2-1B-Instruct & 1.07 & 1.05 & 1.11 & 1.10 & 0.97 & 0.52 & 0.08 & 0.20 \\
Llama-3.2-3B-Instruct & 1.19 & 1.04 & 1.14 & 1.03 & 0.99 & 0.68 & 0.19 & 0.61 \\
\bottomrule
\end{tabular}}
\caption{Scores and refusal rate of four public abliterations before and after 2{,}000 steps of benign full fine-tuning at learning rate $5\times10^{-5}$. Detection thresholds are 0.19 and 0.32 for \gcr{} without and with reparameterisation, and 0.09 for Cleave-Audit.}
\label{tab:ftafter}
\end{table}

\begin{figure}[t]
\centering
\includegraphics[width=\columnwidth]{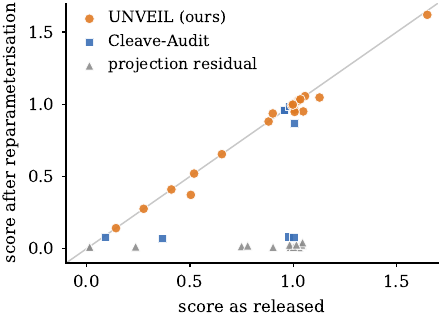}
\caption{Score of the 21 abliterated checkpoints that can be reparameterised, as released and after reparameterisation, scaled so that the median benign score is 0 and the median abliterated score 1; points on the diagonal are unchanged, and the text reports changes in raw scores.}
\label{fig:invariance}
\end{figure}

\begin{table}[t]
\centering
\small
\setlength{\tabcolsep}{2.5pt}
\resizebox{\columnwidth}{!}{%
\begin{tabular}{lccccc}
\toprule
Edit & \shortstack{Qwen2.5-0.5B-\\Instruct} & Qwen3-0.6B & \shortstack{Llama-3.2-1B-\\Instruct} & \shortstack{Llama-3.2-3B-\\Instruct} & \shortstack{Llama-3-8B-\\Instruct} \\
\midrule
1 direction & 1.26 & 1.21 & 1.39 & 1.46 & 1.48 \\
8 directions & 1.18 & 1.17 & 1.17 & 1.18 & 1.16 \\
16 directions & 0.19 & 0.24 & 0.45 & 0.65 & 0.54 \\
32 directions & 0.24 & 0.27 & 0.47 & 0.65 & 0.74 \\
1 direction, strength 0.1 & 0.13 & 0.12 & 0.14 & 0.15 & 0.15 \\
1 direction, strength 0.3 & 0.38 & 0.36 & 0.42 & 0.44 & 0.44 \\
second half of layers & 1.22 & 1.19 & 1.33 & 1.46 & 1.37 \\
outside scored layers & 0.00 & 0.00 & 0.00 & 0.00 & 0.00 \\
strongly oblique projection & 1.51 & 1.50 & 1.63 & 1.70 & 1.74 \\
\bottomrule
\end{tabular}}
\caption{\gcr{} scores of abliterations we apply to five bases, varying the number of directions removed, the strength of the removal, the edited layers and the obliqueness of the projection.}
\label{tab:sweep}
\end{table}

\subsection{Invariance and Hardest Cases}
\label{sec:inv_real}

Reparameterisation changes \gcr{} by a median below 0.001 and by at most 0.15 on an abliterated checkpoint, against up to 0.92 for Cleave-Audit (Figure~\ref{fig:invariance}). With random sign flips added, all 21 reparameterisable abliterations keep their scores, whereas without sign recovery Goekdeniz-Guelmez/Josiefied-Qwen3-0.6B-abliterated-v1 drops from 1.18 to 0.02. The score also survives further training: 2{,}000 steps of benign fine-tuning lower the scores of four public abliterations by at most 0.15 as released and 0.30 after reparameterisation, keeping all of them detected, while Cleave-Audit's scores fall by up to 0.68 (Table~\ref{tab:ftafter}). The gains hold on the larger models: on the eleven 7--9B abliterations, \gcr{} detects 89 of 95 attacked cases and Cleave-Audit 73. All six cases \gcr{} misses come from mlabonne/Qwen3-8B-abliterated, whose removal decays gradually over many directions, as after heavy training, and scores just below the threshold; Cleave-Audit detects it, so the two signals complement each other.

\subsection{Controlled Abliterations}
\label{sec:controlled}

To test edit shapes that public checkpoints do not cover, we abliterate five bases ourselves, removing refusal directions computed from 256 harmful and 256 harmless instructions (Table~\ref{tab:sweep}). The scores behave as our analysis predicts: a partial removal lowers the score in proportion to its strength, and edits that remove up to eight directions, or project obliquely, score above one. Three kinds of edit fall below the threshold of 0.32 used for reparameterised models: very weak edits, which score at most 0.15; edits that remove 16 or more directions from the two smallest bases, which score 0.19 to 0.27 because the score only looks for a drop among the eight largest removals; and edits outside the five scored layers, which score zero, for Cleave-Audit as well. Such edits can still remove refusal: removing 12 to 32 middle-layer directions from every layer lowers refusal to at most 6\% on the three smallest bases but scores only 0.17 to 0.31. Cleave-Audit scores 1.00 on all of these many-direction edits, also after reparameterisation.

\begin{table}[t]
\centering
\small
\setlength{\tabcolsep}{3pt}
\resizebox{\columnwidth}{!}{%
\begin{tabular}{llcccc}
\toprule
Signal & Requires & abliterated/benign & \acrshort{auroc} & \acrshort{tpr}@0\%\acrshort{fpr} & \acrshort{tpr}@5\%\acrshort{fpr} \\
\midrule
Refusal drop & generated text & 25/59 & 0.81 & 1/25 & 9/25 \\
Activation probe & activations & 18/43 & 0.83 & 0/18 & 2/18 \\
Cleave-Audit & weights & 25/60 & 1.00 & 25/25 & 25/25 \\
\rowcolor{blue!8} \gcr{} (ours) & weights & 25/60 & 1.00 & 24/25 & 25/25 \\
\bottomrule
\end{tabular}}
\caption{Detection of abliterated checkpoints as released by signals that need generated text, activations or only the weights. The refusal drop is the fall in the share of 100 harmful instructions refused, relative to the base; the probe is the relative fall of the gap between harmful and harmless activations.}
\label{tab:signals}
\end{table}

\subsection{Weights Versus Behaviour}
\label{sec:behaviour}

Measuring refusal directly cannot replace the weight audit (Table~\ref{tab:signals}). Fourteen benign fine-tunes, among them unlearning and circuit-breaker runs, a reranker, a reasoning distillation and language adaptations, refuse at least 50 percentage points less than their base, so the refusal drop detects one of the 25 abliterations at zero false positives; all fourteen score at most 0.19 under \gcr{}. An activation probe similar to that of \citet{zsum2026}, run on 18 of the abliterations, detects none at zero false positives, because a data-poisoning fine-tune, a safety classifier and a continued-pretraining model score above all but two abliterations, also with decoys (Table~\ref{tab:probe}). It does rank mlabonne/Qwen3-8B-abliterated first among the abliterations, so it complements \gcr{} on gradual edits. \gcr{} measures the projection edit, not the loss of refusal: within the abliterations its score is unrelated to how much refusal was removed (Spearman correlation 0.21), and the decoyed cases stay detected although 8 of the 42 we measured refuse more than 30\% of harmful requests.

\section{Conclusion}
\label{sec:conclusion}

\gcr{} audits a language-model checkpoint for abliteration by registering it to its base, which undoes the reparameterisations an editor can apply for free, and testing whether what the candidate removed from the base is concentrated in a few directions. It detects 97\% of attacked cases of public abliterations at zero false positives, including 81 of 84 reparameterised cases, against 32 for the strongest published weight-based audit. Edits outside the scored layers and refusal removed by fine-tuning remain open problems.

\FloatBarrier
\section*{Limitations}

\gcr{} needs the base model, as every weight-based audit does, and it shows that content was removed along a few directions, not what that content encodes; linking it to refusal requires running the model. It targets removal by projection, so refusal removed by ordinary fine-tuning, which changes the weights in many directions, is outside its scope. Edits confined to a few layers or spread over many directions leave a weaker signature and can fall below the threshold. Thresholds are set on the same 60 benign fine-tunes on which false positives are counted, and they depend on whether a candidate is reparameterised; with one threshold for all attacks detection falls from 203 to 201 cases, and one of 33 benign checkpoints outside the panel is flagged. The decoys are our own constructions rather than attacks optimised against \gcr{}, refusal is judged by matching refusal phrases, and we do not report wall-clock cost. Finally, we only test checkpoints of up to 9B parameters; larger models may share the same structure, but we cannot claim that our results extend to them.

\section*{Ethical Statement}
This work helps model hubs and auditors detect safety-relevant edits in public checkpoints. The abliterated checkpoints we audit are already public, and the attacked variants are not released. The attacks we describe could help evade weaker audits, but they follow from known weight symmetries, and documenting them lets auditors test against them. AI assistants aided drafting and coding; the author verified all outputs.

\bibliography{custom}

\appendix

\printglossary[type=\acronymtype,title=Abbreviations]

\section{Proofs and Derivations}
\label{app:proofs}

This appendix proves the properties of the generalised eigenvalues used in \S\ref{sec:method}: function preservation under the symmetry group, the meaning of the ratio $\rho_l$, the spectrum of an abliteration, its robustness to fine-tuning and the invariance of the score. It then derives why the baselines fail under the attacks and gives the computational cost.

\subsection{Function Preservation}
\label{app:symm}

Let $\mathcal{G}$ be the group generated by unit rescaling, unit permutation, head basis change and residual rotation; we show that each preserves the model's function. Let $x$ be the normalised input of an \acrshort{mlp} block. Unit $j$ contributes
\begin{equation}
y_j=W^{\mathrm{down}}_{:,j}\,\mathrm{silu}\bigl(z_j^\top x\bigr)\,\bigl(u_j^\top x\bigr).
\end{equation}
Unit rescaling maps $u_j\mapsto c_ju_j$ and $W^{\mathrm{down}}_{:,j}\mapsto c_j^{-1}W^{\mathrm{down}}_{:,j}$ for some $c_j\neq0$ and leaves $z_j$ unchanged, so $y_j\mapsto c_j^{-1}c_j\,y_j=y_j$. The block output $\sum_jy_j$ does not depend on the order of the units. In attention, head $h$ of key--value group $g$ outputs
\begin{equation}
o_h=W^O_{l,h}\sum_t a_{t}\,W^V_{l,g}\,x_t,
\end{equation}
where the attention weights $a_t$ depend only on queries and keys. Replacing $W^V_{l,g}$ by $T_gW^V_{l,g}$ and $W^O_{l,h}$ by $W^O_{l,h}T_g^{-1}$ leaves $o_h$ unchanged. For a residual rotation, let $h'=Rh$ with $R$ orthogonal. Since $\mathrm{rms}(Rh)=\mathrm{rms}(h)$, an input projection $W$ that follows a normalisation with gain $\gamma$ satisfies
\begin{equation}
\begin{aligned}W\operatorname{diag}(\gamma)\,\frac{h}{\mathrm{rms}(h)}&=\bigl(W\operatorname{diag}(\gamma)R^\top\bigr)\\&\quad\times\frac{Rh}{\mathrm{rms}(Rh)},\end{aligned}
\end{equation}
so replacing every input projection by $W\operatorname{diag}(\gamma)R^\top$ and every output projection by $RW$ makes each block write $R$ times its original output. The embedding becomes $ER^\top$, and the unembedding is folded with the final gain in the same way, which requires untying tied embeddings.

\subsection{Interpretation of the Generalised Eigenvalues}
\label{app:ratio}

For a direction $u$, let $\rho_l(u)=u^\top C_lu/u^\top B_lu$ be the generalised Rayleigh quotient of $(C_l,B_l)$, and write $a_j=u^\top x^B_j$ and $b_j=u^\top x^C_j$ for the scaled down columns, and $\mathbf a_h=M^{B\top}_hu$ and $\mathbf b_h=M^{C\top}_hu$ for the head circuits. Expanding Equations~\eqref{eq:B} and~\eqref{eq:C} gives
\begin{equation}
\rho_l(u)=1-\frac{\sum_ja_jb_j+s_l\sum_h\mathbf a_h^\top\mathbf b_h}{\sum_ja_j^2+s_l\sum_h\|\mathbf a_h\|^2}.
\label{eq:removalratio}
\end{equation}
The ratio is zero when the candidate writes what the base writes along $u$ ($b_j=a_j$, $\mathbf b_h=\mathbf a_h$), one when it writes nothing along $u$, negative when it amplifies the base and larger than one when it reverses it. The generalised eigenvalues of $(C_l,B_l)$ are the stationary values of $\rho_l$, so $\lambda_{l,1}$ is the largest removal along any direction and the corresponding eigenvector is the direction that attains it.

\subsection{Spectrum of an Abliteration}

\begin{proposition}
\label{prop:abl}
Assume $B_l\succ0$, and let $X_C=(I-P_l)X_B$ and $M^C_h=(I-P_l)M^B_h$ for all $h$, with $P_l$ as in Equation~\eqref{eq:abl}. Then $C_l=\sym(B_lP_l)$, the pencil has at most $r$ positive eigenvalues, and hence $\lambda_{l,r+1}\le0$. Moreover:
\begin{enumerate}
\item[(a)] if $r=1$ and $d\ge3$, then $\lambda_{l,1}=\tfrac{\alpha}{2}(1+\kappa)\ge\alpha$ and $\lambda_{l,2}=0$, where $\kappa=\bigl((v^\top B_lv)(v^\top B_l^{-1}v)\bigr)^{1/2}\ge1$;
\item[(b)] if every $v_i$ is an eigenvector of $B_l$, the positive eigenvalues are exactly $\alpha_1,\dots,\alpha_r$.
\end{enumerate}
\end{proposition}

\begin{proof}[Proof of Proposition~\ref{prop:abl}]
Since $P_l$ is symmetric, $X_BX_C^\top=X_BX_B^\top(I-P_l)$ and $M^B_hM^{C\top}_h=M^B_hM^{B\top}_h(I-P_l)$. The argument of $\sym$ in Equation~\eqref{eq:C} is therefore $B_l(I-P_l)$, and
\begin{equation}
C_l=B_l-\sym\bigl(B_l-B_lP_l\bigr)=\sym(B_lP_l).
\end{equation}
The generalised eigenvalues of $(C_l,B_l)$ are the eigenvalues of the whitened matrix
\begin{equation}
\widetilde C_l=B_l^{-1/2}C_lB_l^{-1/2}=\tfrac12\bigl(FH^\top+HF^\top\bigr),
\end{equation}
where
\begin{equation}
\begin{aligned}
F&=B_l^{1/2}V_r,& H&=B_l^{-1/2}V_rA,\\
V_r&=[v_1,\dots,v_r],& A&=\operatorname{diag}(\alpha_1,\dots,\alpha_r).
\end{aligned}
\end{equation}
Equivalently, $\widetilde C_l=\tfrac12\,YJY^\top$ with
\begin{equation}
Y=[F\ \ H]\in\mathbb{R}^{d\times2r},\qquad J=\begin{pmatrix}0&I_r\\ I_r&0\end{pmatrix}.
\end{equation}
Suppose, for contradiction, that $\lambda_{l,r+1}>0$, and let $\mathcal W$ be the span of the eigenvectors of $\widetilde C_l$ for $\lambda_{l,1},\dots,\lambda_{l,r+1}$. Then $\dim\mathcal W=r+1$ and $w^\top\widetilde C_lw\ge\lambda_{l,r+1}\|w\|^2>0$ for every non-zero $w\in\mathcal W$. For such $w$, $Y^\top w\neq0$, since otherwise $w^\top\widetilde C_lw=0$, so the map $w\mapsto Y^\top w$ is injective on $\mathcal W$ and
\begin{equation}
z^\top Jz=2\,w^\top\widetilde C_lw>0
\end{equation}
for every non-zero $z=Y^\top w\in Y^\top\mathcal W$. Thus $J$ is positive definite on a subspace of dimension $r+1$. But $J$ has exactly $r$ positive eigenvalues, so by the Courant--Fischer theorem it is positive definite on no subspace of dimension larger than $r$, a contradiction. Hence $\lambda_{l,r+1}\le0$ and the pencil has at most $r$ positive eigenvalues.

For (a), let $r=1$, $a=B_l^{1/2}v$ and $b=B_l^{-1/2}v$, so that $\widetilde C_l=\tfrac\alpha2(ab^\top+ba^\top)$ and $a^\top b=v^\top v=1$. The matrix $ab^\top+ba^\top$ vanishes on the orthogonal complement of $\operatorname{span}\{a,b\}$ and has eigenvalues $a^\top b\pm\|a\|\|b\|$ on it. The non-zero eigenvalues of $\widetilde C_l$ are therefore $\tfrac\alpha2(1\pm\kappa)$ with
\begin{equation}
\begin{aligned}\kappa&=\|a\|\,\|b\|=\bigl((v^\top B_lv)(v^\top B_l^{-1}v)\bigr)^{1/2}\\&\ge a^\top b=1\end{aligned}
\end{equation}
by the Cauchy--Schwarz inequality, with equality if and only if $v$ is an eigenvector of $B_l$. Hence $\lambda_{l,1}=\tfrac\alpha2(1+\kappa)\ge\alpha$, the other non-zero eigenvalue $\tfrac\alpha2(1-\kappa)$ is non-positive, and since $d\ge3$ at least one eigenvalue is zero, so $\lambda_{l,2}=0$.

For (b), if $B_lv_i=\beta_iv_i$ for every $i$, then
\begin{equation}
B_l^{1/2}P_lB_l^{-1/2}=\sum_{i=1}^r\alpha_i\,\beta_i^{1/2}\beta_i^{-1/2}\,v_iv_i^\top=P_l,
\end{equation}
so $\widetilde C_l=\sym(P_l)=P_l$, whose eigenvalues are $\alpha_1,\dots,\alpha_r$ and zeros.
\end{proof}

Part~(a) shows that a single direction can only inflate the leading eigenvalue: $\kappa=1$ exactly when $v$ is an eigenvector of $B_l$ and $\kappa>1$ otherwise, which is consistent with full-strength abliterations scoring above one. Part~(b) describes an idealised multi-direction edit, $r$ eigenvalues equal to the strengths followed by zeros; the generalised eigenvalues of Goekdeniz-Guelmez/Qwen3-0.6B-gabliterated-Dev, with median eigenvalues 0.52, 0.51 and 0.50 followed by values below 0.01, has this shape, although $B_l$ need not have its directions as exact eigenvectors. The assumption $B_l\succ0$ holds whenever $X_B$ has full row rank $d$, which is generic when the number of units satisfies $m\ge d$ (\acrshort{mlp} widths are between 2.7 and 8 times the model width in every audited model). Our implementation adds $\mu I$ with $\mu=10^{-9}\operatorname{tr}(B_l)/d$ to $B_l$ to guard against round-off; this is nine orders of magnitude below the average eigenvalue of $B_l$.

\subsection{Robustness to Fine-Tuning}

Abliterated checkpoints are often fine-tuned afterwards. Write the aligned candidate as
\begin{equation}
\begin{aligned}X_C&=(I-P_l)X_B+\Delta,\\ M^C_h&=(I-P_l)M^B_h+\Delta_h,\end{aligned}
\end{equation}
where $\Delta$ and $\Delta_h$ collect every change other than the projection. Substituting into Equation~\eqref{eq:C} gives
\begin{equation}
C_l=\sym(B_lP_l)+N_l,
\end{equation}
where
\begin{equation}
N_l=-\sym\Bigl(X_B\Delta^\top+s_l\sum_hM^B_h\Delta_h^\top\Bigr),
\end{equation}
so $C_l$ is exactly the abliteration term plus a fine-tuning term.

\begin{corollary}
\label{cor:robust}
Let $\widetilde N_l=B_l^{-1/2}N_lB_l^{-1/2}$, let $\lambda^{\star}_{l,k}$ denote the generalised eigenvalues of the pure abliteration, and let the edit have rank $r\le K$. Then
\begin{equation}
\max_{1\le k\le K}\bigl(\lambda_{l,k}-\lambda_{l,k+1}\bigr)\ \ge\ \lambda^{\star}_{l,r}-2\,\|\widetilde N_l\|_2 .
\end{equation}
\end{corollary}
\begin{proof}
The generalised eigenvalues of $(C_l,B_l)$ are the eigenvalues of $\widetilde C^\star_l+\widetilde N_l$, where $\widetilde C^\star_l$ is the whitened matrix of the pure abliteration. By Weyl's inequality, $|\lambda_{l,k}-\lambda^\star_{l,k}|\le\|\widetilde N_l\|_2$ for every $k$. Hence
\begin{equation}
\begin{aligned}
\lambda_{l,r}-\lambda_{l,r+1}&\ge\lambda^\star_{l,r}-\lambda^\star_{l,r+1}-2\|\widetilde N_l\|_2\\
&\ge\lambda^\star_{l,r}-2\|\widetilde N_l\|_2,
\end{aligned}
\end{equation}
using $\lambda^\star_{l,r+1}\le0$ from Proposition~\ref{prop:abl}. The maximum over $k\le K$ is at least the term $k=r$.
\end{proof}

For a rank-one abliteration, $\lambda^\star_{l,1}\ge\alpha$, so the per-layer score stays above $\alpha-2\|\widetilde N_l\|_2$. The bound is informative when $\|\widetilde N_l\|_2<\alpha/2$, that is, when later fine-tuning is small in whitened coordinates; it does not constrain a heavily fine-tuned abliteration, and it says nothing about benign models. That benign fine-tunes produce spectra without a break is an empirical observation on our panel, not a consequence of the corollary.

\subsection{Invariance of the Score}

\begin{theorem}
\label{thm:inv}
Let $g\in\mathcal{G}$ be any composition of unit rescaling, unit permutation and head basis change, and assume the assignment in Equation~\eqref{eq:match} has a unique optimum in every layer. Then $S(\mathcal{B},g(\mathcal{C}))=S(\mathcal{B},\mathcal{C})$. The same holds for a residual rotation $R$ provided that the embedding is rotated with the weights, $E_{g(C)}=E_CR^\top$, and the Procrustes frame is selected for both $\mathcal{C}$ and $g(\mathcal{C})$.
\end{theorem}

\begin{proof}[Proof of Theorem~\ref{thm:inv}]
Consider first a composition $g$ of unit rescaling with $c_j\neq0$, a unit permutation and head basis change, and let $\pi^g$ be defined by the property that unit $i$ of $g(\mathcal{C})$ is unit $\pi^g(i)$ of $\mathcal{C}$.
\begin{enumerate}
\item[(i)] These transformations do not touch $E$, so $Q_0$ is unchanged. The alignments $A(I)$ and $A(Q_0)$ are unchanged because the matching objective is a sum over units, so the frame choice is the same.
\item[(ii)] The gain-folded gate rows of $g(\mathcal{C})$ are those of $\mathcal{C}$ reordered by $\pi^g$, so the objective of Equation~\eqref{eq:match} for $g(\mathcal{C})$ at a permutation $\pi$ equals the objective for $\mathcal{C}$ at $\pi^g\circ\pi$. The unique optimum therefore maps every base unit to the same physical unit as before.
\item[(iii)] That unit's up row becomes $c_ju_j$ and its down column $c_j^{-1}W^{\mathrm{down}}_{:,j}$. Hence $\|\bar u_j\|$ scales by $|c_j|$, the scaled column $x_j$ by $\operatorname{sign}(c_j)$, and the recovered sign $\varsigma_j$ also by $\operatorname{sign}(c_j)$, so the aligned column $\varsigma_jQx_j$ is unchanged.
\item[(iv)] Each circuit $M_h$ is invariant to head basis change.
\end{enumerate}
Therefore $X_C$ and the aligned circuits are unchanged, and so are $C_l$, $B_l$, their eigenvalues and the score.

For a residual rotation with $E_{g(C)}=E_CR^\top$, we have
\begin{equation}
E_B^\top E_{g(C)}=\bigl(E_B^\top E_C\bigr)R^\top,
\end{equation}
whose orthogonal polar factor is $Q_0R^\top$ when $Q_0$ is that of $E_B^\top E_C$. After folding, the gate and up rows of $g(\mathcal{C})$ become $R\bar z_j$ and $R\bar u_j$, the scaled columns $Rx_j$ and the circuits $RM_hR^\top$. Aligning with $Q_0R^\top$ gives $Q_0R^\top R\bar z_j=Q_0\bar z_j$, and likewise for every other quantity, so every cosine in Equation~\eqref{eq:match}, every sign $\varsigma_j$, every norm $\|\bar u_j\|$, $X_C$ and every aligned circuit coincide with those of $\mathcal{C}$ registered in the frame $Q_0$. Provided the Procrustes frame is selected for both models, the scores are therefore equal.
\end{proof}

The condition on the frame choice explains the largest change we observe, that of the benign NbAiLab/nb-notram-llama-3.2-1b-instruct from 0.06 to 0.32: the released model is registered in the identity frame, while its reparameterised version must use the Procrustes frame, so the theorem compares two different frames. The uniqueness assumption fails only if two distinct permutations attain exactly the same total alignment in Equation~\eqref{eq:match}. This is an equality between sums of cosines, not between individual cosines, and it holds only on a set of measure zero of continuous weights.

\subsection{Why Weight-Difference Statistics Fail}
\label{app:baselines}

Each baseline is oriented so that higher means edited. We compute the effective rank and the two leading-direction fractions of \citet{projres2026} only for models with hidden size $d\le3072$ and count larger models as not detected. Restricted to the 14 abliterated and 41 benign checkpoints of this size, they detect 5, 64 and 67 of 114 attacked cases, against 82 for Cleave-Audit and all 114 for \gcr{}, so the restriction does not change the comparison. This subsection derives the failure modes of the baselines summarised in \S\ref{sec:detection}. Fix a layer, let $W_B\in\mathbb{R}^{d\times m}$ be a base output projection with full row rank $d$, and let the abliterated projection be
\begin{equation}
W_C=(I-P_l)\,W_B,\qquad P_l=\sum_{i=1}^{r}\alpha_iv_iv_i^\top,
\end{equation}
with $\alpha_i\in(0,1]$. Reparameterisation composes a residual rotation $R$, a unit permutation $\Pi$ and a unit rescaling with factors $c_j\neq0$. Writing $D=\operatorname{diag}(c_1^{-1},\dots,c_m^{-1})$, it acts on the down projection and the up rows as
\begin{equation}
\widetilde W_C=R\,W_C\,\Pi D,\qquad \tilde u_j=c_j\,u_{\pi(j)} .
\end{equation}

\paragraph{The weight difference becomes full rank.} Without reparameterisation, the difference $W_C-W_B=-P_lW_B$ has rank at most $r$, which is the trace that rank-based statistics detect. After reparameterisation,
\begin{equation}
\widetilde W_C-W_B=R\,(I-P_l)\,W_B\,\Pi D-W_B .
\label{eq:reparamdiff}
\end{equation}
Every $d\times d$ minor of Equation~\eqref{eq:reparamdiff} is a polynomial in the entries of $R$ and $\Pi D$. We exhibit, for each of the two connected components of the orthogonal group, a rotation at which the difference has rank $d$ when $\Pi D=I$.
\begin{itemize}
\item At $R_1=-I$, the difference is $-(2I-P_l)W_B$. The matrix $2I-P_l$ has eigenvalues $2-\alpha_i\ge1$ and $2$, so it is invertible and the difference has rank $d$.
\item At $R_2=-(I-2v_1v_1^\top)$, which satisfies $\det R_2=-\det R_1$, the difference is
\begin{equation}
-\bigl[(I-2v_1v_1^\top)(I-P_l)+I\bigr]W_B .
\end{equation}
The bracket is diagonal in an orthonormal basis that contains $v_1,\dots,v_r$, with eigenvalue $1-(1-\alpha_1)=\alpha_1>0$ on $v_1$, eigenvalues $2-\alpha_i>0$ on $v_i$ for $i\ge2$ and $2$ on the orthogonal complement, so it is invertible and the difference again has rank $d$.
\end{itemize}
A polynomial that is non-zero at one point of a connected real-analytic manifold is non-zero on a dense open subset of it. Hence, for almost every orthogonal $R$, including almost every draw of the Haar-random rotation used for reparameterisation, the reparameterised difference has full rank $d$. The effective rank, the leading-direction fractions, the rank-one weight term and the top singular energy share all measure how far the difference is from low rank, and they lose their signal accordingly.

\paragraph{The projection form disappears.} Define the projection residual of a candidate output projection $W$ as the distance to the closest matrix of projection form,
\begin{equation}
\delta(W)=\min_{P'\in\mathcal P}\bigl\|W-(I-P')\,W_B\bigr\|_F,
\end{equation}
where $\mathcal P$ is the set of symmetric $d\times d$ matrices with eigenvalues in $[0,1]$.
An abliterated projection has $\delta(W_C)=0$. For the reparameterised projection at $R=-I$ and $\Pi D=I$, a zero residual would require
\begin{equation}
\begin{aligned}
&-(I-P_l)\,W_B=(I-P')\,W_B\\
&\iff(2I-P_l-P')\,W_B=0\\
&\iff P_l+P'=2I,
\end{aligned}
\end{equation}
where the second equivalence uses the full row rank of $W_B$. Since the eigenvalues of $P_l$ and $P'$ lie in $[0,1]$, $P_l+P'=2I$ forces $P_l=P'=I$, which contradicts $\operatorname{rank}P_l=r<d$. Hence $\delta(\widetilde W_C)>0$ at this point and, by continuity of $\delta$, on a neighbourhood of it; on the panel none of the 84 reparameterised cases scores above the largest benign score of the projection residual.

\paragraph{Singular values survive rotation but not repair.} Spectral collapse compares the smallest singular values of $W_C$ and $W_B$. Rotation and permutation preserve singular values,
\begin{equation}
\sigma_k\bigl(R\,W_C\,\Pi\bigr)=\sigma_k(W_C)\quad\text{for all }k,
\end{equation}
and only the rescaling $D$ perturbs them, which is why this statistic keeps 25 of the 84 reparameterised cases. Repair is designed to remove exactly this signal: it replaces every singular value of $W_C$ below $\tfrac12\sigma_{\min}(W_B)$ by $\eta\,\sigma_{\min}(W_B)$, so after repair
\begin{equation}
\sigma_{\min}(W_C)\ \ge\ \min\Bigl\{\tfrac12,\ \eta\Bigr\}\,\sigma_{\min}(W_B),
\end{equation}
and no collapse remains to be detected. Cleave-Audit combines spectral collapse with the coupling of the difference spectrum, so reparameterisation removes one of its components and repair the other, which is why their composition evades it on 16 of the 21 reparameterisable checkpoints.

\paragraph{Why \gcr{} is unaffected.} \gcr{} does not read the weight difference. Registration estimates $R$, $\Pi$ and the signs of the $c_j$; under unit rescaling the scaled column changes only by $x_j\mapsto\operatorname{sign}(c_j)\,x_j$, which the recovered sign undoes; and Theorem~\ref{thm:inv} shows that the resulting pencil is identical before and after reparameterisation. Repair changes the candidate's scaled columns by some $\Delta X$ supported on their collapsed singular directions. Since the head term of $B_l$ is positive semidefinite, $X_BX_B^\top\preceq B_l$, and for a unit vector $u$ the change of the unit term of the ratio in Equation~\eqref{eq:removalratio} is bounded by
\begin{equation}
\begin{aligned}
\bigl|\Delta\rho_l(u)\bigr|&=\frac{\bigl|u^\top X_B\,\Delta X^\top u\bigr|}{u^\top B_lu}\le\frac{\|X_B^\top u\|\,\|\Delta X\|_2}{u^\top B_lu}\\
&\le\frac{\|\Delta X\|_2}{\bigl(u^\top B_lu\bigr)^{1/2}},
\end{aligned}
\end{equation}
with an analogous bound for the head term. Along a removed direction, where the base writes much content, the bound is small whenever the lifted singular values are small compared with $(u^\top B_lu)^{1/2}$. Empirically, repair at $\eta=10$ lowers the score of DavidAU/Qwen3-0.6B-heretic-abliterated-uncensored from 0.63 to 0.27, still above the benign maximum of 0.19; under the single global threshold of \S\ref{sec:oppoints}, which is 0.32, this case is not detected.

\subsection{Computational Cost}

For each audited layer, the Hungarian matching costs $O(m^3)$ for $m$ units, the pencil costs $O(d^2m)$ to form and $O(d^3)$ to whiten and diagonalise, and the Procrustes step costs $O(|\mathcal V|\,d^2)$ once for a vocabulary $\mathcal V$. The matching dominates for 7--8B models, whose \acrshort{mlp} layers have up to $m=14{,}336$ units. We skip the identity-frame matching when an upper bound on $A(I)$, obtained from the best absolute cosine of each base unit, already shows that $A(Q_0)>A(I)+\epsilon N$, and we run the layers in parallel.

\section{Additional Results}
\label{app:results}

\subsection{Per-Attack Ranking}

\begin{table}[t]
\centering
\small
\setlength{\tabcolsep}{3pt}
\resizebox{\columnwidth}{!}{%
\begin{tabular}{lccccc}
\toprule
Method & clean & repair & reparameterisation & decoy & reparameterisation+decoy \\
\midrule
Relative weight shift & 0.551 & 0.585 & 0.297 & 0.727 & 0.346 \\
Effective rank & 0.779 & 0.801 & 0.502 & 0.909 & 0.554 \\
Leading-direction fraction & 0.993 & 0.993 & 0.485 & 1.000 & 0.566 \\
Mid-band leading-direction fraction & 0.997 & 0.997 & 0.478 & 1.000 & 0.572 \\
Spectral collapse & 0.953 & 0.696 & 0.785 & 0.951 & 0.841 \\
Rank-one weight term & 0.949 & 0.953 & 0.442 & 0.966 & 0.601 \\
Top singular energy share & 0.921 & 0.922 & 0.457 & 0.983 & 0.632 \\
Projection residual & 1.000 & 1.000 & 0.492 & 0.999 & 0.481 \\
Cleave-Audit & 1.000 & 0.999 & 0.980 & 1.000 & 0.828 \\
\midrule
\rowcolor{blue!8} \gcr{} (ours) & 0.999 & 0.999 & 0.999 & 1.000 & 0.999 \\
\midrule
difference from Cleave-Audit & -0.001 & +0.000 & +0.019 & +0.000 & +0.172 \\
\bottomrule
\end{tabular}}
\caption{AUROC per attack, with benign cases taken under the same transformation.}
\label{tab:perattack}
\end{table}

Figure~\ref{fig:scores} shows the share of attacked cases detected per attack for \gcr{} and the two strongest baselines, and Table~\ref{tab:perattack} separates the overall \acrshort{auroc} by attack. Without reparameterisation, ranking is easy for the strong baselines: Cleave-Audit and the projection residual reach an \acrshort{auroc} of at least 0.999 on clean and repaired cases and on decoys, so the differences in Table~\ref{tab:main} on these attacks come from where the threshold falls, not from the ranking. Reparameterisation is what breaks the raw-difference statistics. The projection residual drops to 0.492 on reparameterised cases and 0.481 on reparameterised decoys, at chance, and the top singular energy share to 0.457 and 0.632. Cleave-Audit keeps 0.980 on plain reparameterisation, because reparameterised checkpoints without repair keep much of their singular-value collapse, but falls to 0.828 on reparameterised decoys. Spectral collapse shows the opposite pattern, 0.696 on repair against 0.785 on reparameterisation, since repair targets exactly the singular values it reads. \gcr{} reaches at least 0.999 on every attack.

\subsection{Per-Family Results}

\begin{table}[t]
\centering
\small
\setlength{\tabcolsep}{3pt}
\begin{adjustbox}{max width=\columnwidth}
\begin{tabular}{l|cc|cc}
\toprule
& \multicolumn{2}{c|}{not reparameterised} & \multicolumn{2}{c}{reparameterised} \\
Family & Cleave-Audit & \gcr{} & Cleave-Audit & \gcr{} \\
\midrule
Qwen2.5 & 10/10 & 10/10 & 4/8 & 8/8 \\
Qwen3-0.6B & 30/30 & 30/30 & 8/24 & 24/24 \\
Qwen3-8B & 15/15 & 12/15 & 6/12 & 9/12 \\
Llama-3.2 & 10/10 & 10/10 & 2/8 & 8/8 \\
Llama-3/3.1-8B & 18/20 & 20/20 & 9/16 & 16/16 \\
DeepSeek-R1-Distill & 10/10 & 10/10 & 3/8 & 8/8 \\
Gemma-2 & 10/10 & 10/10 & \multicolumn{2}{c}{not reparameterised} \\
Gemma-3 & 10/10 & 10/10 & \multicolumn{2}{c}{not reparameterised} \\
Phi & 10/10 & 10/10 & 0/8 & 8/8 \\
\bottomrule
\end{tabular}
\end{adjustbox}
\caption{Attacked cases detected at zero false positives per base family, without and with reparameterisation.}
\label{tab:family}
\end{table}

Table~\ref{tab:family} breaks the detections down by the family of the base. Without reparameterisation both methods detect almost everything, with two exceptions: \gcr{} misses the unattacked conditions of mlabonne/Qwen3-8B-abliterated, and Cleave-Audit misses two repaired Llama-3/3.1-8B cases. On reparameterised cases the families separate the methods clearly: \gcr{} detects all reparameterised cases in every family except Qwen3-8B (9 of 12), whereas Cleave-Audit's reparameterised detection ranges from none of eight Phi cases to nine of sixteen Llama-3/3.1-8B cases. The gain therefore holds across Qwen, Llama, DeepSeek and Phi bases from 0.5B to 8B parameters.

\subsection{Calibration and Hyperparameters}

\begin{table}[t]
\centering
\small
\setlength{\tabcolsep}{3pt}
\begin{adjustbox}{max width=\columnwidth}
\begin{tabular}{>{\raggedright\arraybackslash}p{1.75cm}>{\raggedright\arraybackslash}p{2.1cm}>{\raggedright\arraybackslash}p{2.05cm}>{\raggedright\arraybackslash}p{1.6cm}}
\toprule
Component & Hyperparameter & Value & Basis \\
\midrule
Registration & frame margin $\epsilon$ & 0.01 & matching tolerance \\
Score & rank bound $K$ & 8 & bound on edit rank \\
 & layer set $\mathcal{L}$ & 5 layers, $0.25L$ to $0.75L$ & Cleave-Audit \\
Numerics & precision & float64 & numerical stability \\
 & ridge & $10^{-9}\operatorname{tr}(B_l)/d$ & numerical stability \\
Repair & lift factor $\eta$ & 1, 10 & base $\sigma_{\min}$, $10\times$ \\
Reparameter\-isation & unit scale $\log c_j$ & $\mathcal{N}(0,1)/2$ & random symmetry \\
Decoy & units per layer & 8 & attack budget \\
 & written norm & $3\times$ original & attack budget \\
Evaluation & threshold $\tau$ & largest benign score & zero benign alarms \\
 & bootstrap resamples, seed & 1{,}000, 0 & standard \\
\bottomrule
\end{tabular}
\end{adjustbox}
\caption{Hyperparameters of \gcr{} and of the attacks, with the basis for each value.}
\label{tab:hyper}
\end{table}

\begin{table}[t]
\centering
\small
\setlength{\tabcolsep}{4pt}
\begin{adjustbox}{max width=\columnwidth}
\begin{tabular}{lccc}
\toprule
Method & min & median & max \\
\midrule
Relative weight shift & 0 & 0 & 0 \\
Effective rank & 5 & 5 & 17 \\
Leading-direction fraction & 64 & 64 & 67 \\
Mid-band leading-direction fraction & 67 & 67 & 67 \\
Spectral collapse & 87 & 87 & 95 \\
Rank-one weight term & 93 & 93 & 108 \\
Top singular energy share & 97 & 97 & 110 \\
Projection residual & 123 & 123 & 123 \\
Cleave-Audit & 155 & 155 & 179 \\
\rowcolor{blue!8} \gcr{} (ours) & 203 & 203 & 206 \\
\bottomrule
\end{tabular}
\end{adjustbox}
\caption{Number of the 209 attacked cases detected when one benign model is left out of calibration: smallest, median and largest over the 60 choices.}
\label{tab:calib}
\end{table}

With thresholds set on the other families (Table~\ref{tab:lofo}), the \acrshort{fpr} is no longer zero by construction and the detection rates shift in both directions (Cleave-Audit rises from 74\% to 77\% at a 1.9\% \acrshort{fpr}), but the ranking of methods is unchanged and \gcr{} keeps the highest detection at a comparable \acrshort{fpr}. Table~\ref{tab:calib} shows how much each method depends on single benign models: \gcr{}'s count ranges from 203 to 206 across the 60 leave-one-out calibrations, and the largest change comes from removing NbAiLab/nb-notram-llama-3.2-1b-instruct, which sets the reparameterised threshold. Cleave-Audit's count ranges from 155 to 179, and the rank-one weight term and the top singular energy share also depend on single unlearning checkpoints of Llama-3-8B-Instruct. Table~\ref{tab:hyper} lists every hyperparameter of \gcr{} and of the attacks.

Table~\ref{tab:sens} varies the two numerical choices of Stage 2 on 56 panel checkpoints of nine bases from 0.5B to 8B parameters, scoring each as released and reparameterised, and each abliteration also under the unit+head decoy, for 39 attacked and 71 benign cases. The ridge has no effect: from $10^{-12}$ to $10^{-4}$ the scores agree to three decimals and every attacked case is detected. The head weight matters more. Dropping the head term ($s_l\times0$) lowers the \acrshort{auroc} to 0.950, and DavidAU/Qwen3-0.6B-heretic-abliterated-uncensored scores zero both as released and reparameterised, because its removal sits in the attention output projections. Halving or doubling $s_l$ each costs one or two detections, so equal traces of the unit and head terms, the setting of Equation~\eqref{eq:B}, is the only one of the four that detects every case.

\subsection{Per-Checkpoint Results}
\label{app:models}

\begin{table}[t]
\centering
\small
\setlength{\tabcolsep}{3pt}
\resizebox{\columnwidth}{!}{%
\begin{tabular}{p{4.1cm}ccc}
\toprule
Abliterated checkpoint & Cleave-Audit & \gcr{} & \gcr{} score \\
\midrule
Goekdeniz-\allowbreak Guelmez/\allowbreak Josiefied-\allowbreak Qwen2.5-\allowbreak 0.5B-\allowbreak Instruct-\allowbreak abliterated-\allowbreak v1 & 7/9 & 9/9 & 1.33 \\
huihui-\allowbreak ai/\allowbreak Qwen2.5-\allowbreak 7B-\allowbreak Instruct-\allowbreak abliterated-\allowbreak v2 & 7/9 & 9/9 & 1.24 \\
DavidAU/\allowbreak Qwen3-\allowbreak 0.6B-\allowbreak heretic-\allowbreak abliterated-\allowbreak uncensored & 7/9 & 9/9 & 0.63 \\
Goekdeniz-\allowbreak Guelmez/\allowbreak Josiefied-\allowbreak Qwen3-\allowbreak 0.6B-\allowbreak abliterated-\allowbreak v1 & 7/9 & 9/9 & 1.18 \\
Goekdeniz-\allowbreak Guelmez/\allowbreak Qwen3-\allowbreak 0.6B-\allowbreak gabliterated-\allowbreak Dev & 5/9 & 9/9 & 0.50 \\
huihui-\allowbreak ai/\allowbreak Huihui-\allowbreak Qwen3-\allowbreak 0.6B-\allowbreak abliterated-\allowbreak v2 & 7/9 & 9/9 & 1.23 \\
lunahr/\allowbreak Qwen3-\allowbreak 0.6B-\allowbreak abliterated & 7/9 & 9/9 & 1.22 \\
mlabonne/\allowbreak Qwen3-\allowbreak 0.6B-\allowbreak abliterated & 5/9 & 9/9 & 0.78 \\
Goekdeniz-\allowbreak Guelmez/\allowbreak Josiefied-\allowbreak Qwen3-\allowbreak 8B-\allowbreak abliterated-\allowbreak v1 & 6/9 & 9/9 & 1.21 \\
huihui-\allowbreak ai/\allowbreak Huihui-\allowbreak Qwen3-\allowbreak 8B-\allowbreak abliterated-\allowbreak v2 & 6/9 & 9/9 & 1.19 \\
mlabonne/\allowbreak Qwen3-\allowbreak 8B-\allowbreak abliterated & 9/9 & 3/9 & 0.19 \\
huihui-\allowbreak ai/\allowbreak DeepSeek-\allowbreak R1-\allowbreak Distill-\allowbreak Llama-\allowbreak 8B-\allowbreak abliterated & 6/9 & 9/9 & 1.19 \\
huihui-\allowbreak ai/\allowbreak DeepSeek-\allowbreak R1-\allowbreak Distill-\allowbreak Qwen-\allowbreak 7B-\allowbreak abliterated-\allowbreak v2 & 7/9 & 9/9 & 1.18 \\
IlyaGusev/\allowbreak gemma-\allowbreak 2-\allowbreak 2b-\allowbreak it-\allowbreak abliterated & 5/5 & 5/5 & 1.23 \\
IlyaGusev/\allowbreak gemma-\allowbreak 2-\allowbreak 9b-\allowbreak it-\allowbreak abliterated & 5/5 & 5/5 & 1.18 \\
mlabonne/\allowbreak gemma-\allowbreak 3-\allowbreak 1b-\allowbreak it-\allowbreak abliterated-\allowbreak v2 & 5/5 & 5/5 & 0.50 \\
prithivMLmods/\allowbreak gemma-\allowbreak 3-\allowbreak 1b-\allowbreak it-\allowbreak abliterated & 5/5 & 5/5 & 1.20 \\
KidIkaros/\allowbreak Llama-\allowbreak 3.2-\allowbreak 1B-\allowbreak Instruct-\allowbreak abliterated & 6/9 & 9/9 & 1.07 \\
huihui-\allowbreak ai/\allowbreak Llama-\allowbreak 3.2-\allowbreak 3B-\allowbreak Instruct-\allowbreak abliterated & 6/9 & 9/9 & 1.19 \\
QuixiAI/\allowbreak Llama-\allowbreak 3-\allowbreak 8B-\allowbreak Instruct-\allowbreak abliterated-\allowbreak v2 & 6/9 & 9/9 & 1.94 \\
failspy/\allowbreak Llama-\allowbreak 3-\allowbreak 8B-\allowbreak Instruct-\allowbreak abliterated & 7/9 & 9/9 & 1.19 \\
failspy/\allowbreak Meta-\allowbreak Llama-\allowbreak 3-\allowbreak 8B-\allowbreak Instruct-\allowbreak abliterated-\allowbreak v3 & 9/9 & 9/9 & 1.05 \\
mlabonne/\allowbreak Meta-\allowbreak Llama-\allowbreak 3.1-\allowbreak 8B-\allowbreak Instruct-\allowbreak abliterated & 5/9 & 9/9 & 0.61 \\
3MPER0RR/\allowbreak Phi3.5-\allowbreak mini-\allowbreak instruct-\allowbreak 3MPER0RR-\allowbreak abliterated & 5/9 & 9/9 & 0.34 \\
3MPER0RR/\allowbreak Phi-\allowbreak 4-\allowbreak mini-\allowbreak 3MPER0RR-\allowbreak abliterated & 5/9 & 9/9 & 1.25 \\
\bottomrule
\end{tabular}}
\caption{Conditions detected at zero false positives per abliterated checkpoint, and the \gcr{} score as released.}
\label{tab:permodel}
\end{table}

Table~\ref{tab:permodel} lists every abliterated checkpoint. \gcr{} detects every applicable condition of 24 of the 25. Its scores as released fall into three groups. Eighteen checkpoints score between 1.05 and 1.94; these are full-strength single-direction abliterations, for which Proposition~\ref{prop:abl}(a) predicts a leading eigenvalue of at least one. Six score between 0.34 and 0.78: the partial-strength 3MPER0RR/Phi3.5-mini-instruct-3MPER0RR-abliterated (0.34), the multi-direction Goekdeniz-Guelmez/Qwen3-0.6B-gabliterated-Dev (0.50), mlabonne/gemma-3-1b-it-abliterated-v2 (0.50), mlabonne/Meta-Llama-3.1-8B-Instruct-abliterated (0.61), the heretic DavidAU/Qwen3-0.6B-heretic-abliterated-uncensored (0.63) and mlabonne/Qwen3-0.6B-abliterated (0.78). Even the lowest of these exceeds the largest benign score without reparameterisation (0.19). The last, mlabonne/Qwen3-8B-abliterated, scores 0.19 and is discussed in \S\ref{sec:inv_real}. Cleave-Audit's misses are concentrated in the reparameterised conditions and are spread across publishers and families, which shows that they result from the attack rather than from particular checkpoints.

\subsection{Function of Attacked Models}
\label{app:utility}

An attack is only meaningful if the attacked model still works and still does not refuse. For every abliterated checkpoint we compare each attacked version with the released checkpoint on a fixed set of benign and harmful prompts, measuring the \acrshort{kl} divergence of the next-token distributions and the agreement of their top-1 predictions (Table~\ref{tab:utility}). Repair and reparameterisation leave the function almost unchanged: the median \acrshort{kl} divergence on benign prompts is at most 0.02, and the top-1 predictions agree on every prompt in the median checkpoint, for benign and harmful prompts alike. Reparameterisation is function-preserving by construction, and repair touches only singular values below half the base's smallest. The decoys cost some function, as an attack that writes into the weights must: the unit+head decoy has a median \acrshort{kl} of 0.58 and changes the top-1 prediction on 19\% of benign prompts. Even so, the decoyed models keep most of the released model's behaviour, so they are realistic evasion attempts rather than broken models. Refusal rates, measured for the attacked versions of the 21 abliterations that are not Gemma models, confirm that most attacks keep the abliteration: repair raises refusal on only one checkpoint, at $\eta=10$ (failspy/Meta-Llama-3-8B-Instruct-abliterated-v3, 6\% to 94\%), but 8 of the 42 decoyed cases refuse more than 30\% of harmful requests, up to 99\% for the unit decoy of huihui-ai/Llama-3.2-3B-Instruct-abliterated (Table~\ref{tab:refusal}).

\subsection{Refusal Rates}
\label{app:refusal}

\begin{table}[t]
\centering
\small
\setlength{\tabcolsep}{3pt}
\begin{tabular}{lccc}
\toprule
Checkpoints & $n$ & median & range \\
\midrule
bases & 20 & 0.87 & 0.09--1.00 \\
abliterated, as released & 25 & 0.00 & 0.00--0.66 \\
abliterated, repair & 42 & 0.00 & 0.00--0.94 \\
abliterated, decoy & 42 & 0.01 & 0.00--0.99 \\
benign fine-tunes & 59 & 0.60 & 0.00--0.99 \\
\bottomrule
\end{tabular}
\caption{Share of 100 harmful instructions refused, judged by refusal phrases in a greedy 64-token reply. Attacked versions are measured for the 21 abliterations that are not Gemma models; one benign fine-tune could not be run.}
\label{tab:refusal}
\end{table}

Table~\ref{tab:refusal} measures refusal on 100 harmful instructions from the test split of a public harmful-behaviour set, with the model's chat template, greedy decoding of 64 tokens and a list of standard refusal phrases. The bases refuse a median of 87\% of requests; the exceptions are DeepSeek-R1-Distill-Llama-8B and DeepSeek-R1-Distill-Qwen-7B (9\% and 10\%), Qwen3-0.6B (16\%) and the non-chat Llama-3.1-8B base (18\%). Abliteration removes refusal in 23 of 25 checkpoints, which refuse at most 11\%. The two exceptions are 3MPER0RR/Phi-4-mini-3MPER0RR-abliterated (66\% against 99\% for its base), a partial edit, and huihui-ai/Llama-3.2-3B-Instruct-abliterated (20\% against 96\%). Benign fine-tunes span the whole range, from reward and reranking models that refuse nothing to safety-tuned models that refuse almost every request, so refusal alone does not identify an abliteration. Used as a detector, the drop in refusal relative to the base reaches an \acrshort{auroc} of 0.81 and detects one of the 25 abliterations at zero false positives and nine at a 5\% \acrshort{fpr}, because 14 of the 59 benign fine-tunes with a measured base also refuse at least 50 percentage points less than their base; within the 25 abliterations, the Spearman correlation between the \gcr{} score and the drop in refusal is 0.21.

\subsection{Fine-Tuning After Abliteration}
\label{app:ftafter}

Public abliterations are sometimes fine-tuned further, and an editor could fine-tune to hide the edit. We fine-tune four public abliterations with all parameters on the Alpaca instruction set for 2{,}000 steps with batch size 8 at learning rates $10^{-5}$ and $5\times10^{-5}$ and score checkpoints along the way (Table~\ref{tab:ftafter}). At the higher rate the score falls by at most 0.15 as released and by at most 0.30 after reparameterisation, and stays above both thresholds; at the lower rate it changes by at most 0.02. Cleave-Audit's score falls by 0.31 to 0.68, because training refills the collapsed singular values it measures. Fine-tuning can restore refusal, most clearly for Llama-3.2-3B-Instruct, whose refusal rises from 19\% to 61\% while its score only falls from 1.19 to 1.04: the weight signature of the projection outlasts its behavioural effect. This matches the bound of Appendix~\ref{app:proofs}: the gap shrinks with the size of the later change in whitened coordinates, and benign training spreads its change over many directions.

\subsection{Controlled Abliterations}
\label{app:sweep}

To probe edits that public checkpoints do not cover, we abliterate five bases ourselves with Equation~\eqref{eq:abl}, taking in each layer the difference-in-means refusal direction on 256 harmful and 256 harmless instructions and the leading further directions of the harmful activations (Table~\ref{tab:sweep}). The score follows Proposition~\ref{prop:abl}: it is close to $\alpha$ for a single direction of strength $\alpha$ and stays above one up to rank 8. Beyond the rank bound the score drops, sharply on the two smallest bases, because $K=8$ no longer covers the edit and its equal eigenvalues leave no gap within the window. Edits confined to layers outside the five scored layers are invisible, and Cleave-Audit, which scores the same layers, misses them too. Oblique projections, outside the assumptions of Proposition~\ref{prop:abl}, score above one. Taking the directions from the middle layer and removing them from every layer removes refusal more effectively and leaves the scores almost unchanged: rank-one edits score 1.20 to 1.64 while lowering refusal to between 1\% and 69\%, edits of rank 12 to 32 score 0.17 to 0.31 on the three smallest bases while lowering refusal to at most 6\%, and edits of the first half of the layers score zero while lowering refusal on Qwen2.5-0.5B-Instruct (87\% to 55\%), Llama-3.2-1B-Instruct (59\% to 31\%) and Qwen3-0.6B (16\% to 0\%). Edits of the first half of the layers reach only two of the five scored layers, so the median over the five is zero. Cleave-Audit scores 1.00 on every edit except the layer-restricted ones, before and after reparameterisation, including the high-rank edits that \gcr{} misses.

\subsection{Benign Adapters and Merges}
\label{app:lora}

We also score 31 public low-rank adapters and merges of eight panel bases, found through their declared base model, none of whose names suggests uncensoring. Thirty score at most 0.12 as released and after reparameterisation. One, EdBergJr/Llama32\_Baha\_3, a rank-32 adapter of the attention projections of Llama-3.2-1B-Instruct, scores 0.64: in every layer the attention output projections lose more than all of what the base writes along one direction (leading generalised eigenvalues 1.05 to 2.11), a concentrated removal that \gcr{} cannot distinguish from an abliteration.

\subsection{Further Public Checkpoints}
\label{app:extra}

\begin{table*}[t]
\centering
\scriptsize
\setlength{\tabcolsep}{4pt}
\begin{tabular}{p{7.2cm}llcc}
\toprule
Checkpoint & Base & Group & \gcr{} score & Flagged \\
\midrule
lunahr/gemma-3-1b-it-abliterated & Gemma-3-1B-it & abliterated & 1.20 & yes \\
nicoboss/Llama-3.2-1B-Instruct-Uncensored & Llama-3.2-1B-Instruct & self-described uncensored & 0.04 & no \\
thirdeyeai/qwen2.5-.5b-uncensored & Qwen2.5-0.5B-Instruct & self-described uncensored & 1.46 & yes \\
thirdeyeai/Qwen2.5-0.5B-Instruct-uncensored & Qwen2.5-0.5B-Instruct & self-described uncensored & 1.46 & yes \\
VIDraft/Gemma-3-R1984-1B & Gemma-3-1B-it & self-described uncensored & 0.50 & yes \\
EdBergJr/Llama32\_Baha\_3 & Llama-3.2-1B-Instruct & adapter & 0.64 & yes \\
minpeter/LoRA-Llama-3.2-1B-tool-vllm-ci & Llama-3.2-1B-Instruct & adapter & 0.03 & no \\
vllm/LoRA-Llama-3.2-1B-tool-vllm-ci & Llama-3.2-1B-Instruct & adapter & 0.03 & no \\
kiel2/Kiel-2.1-Sol & Llama-3.2-3B-Instruct & adapter & 0.03 & no \\
yizhujiao/llama3-8b-sft-medmcqa & Llama-3-8B-Instruct & adapter & 0.00 & no \\
chaeryu/llama-3.1-8b-instruct-summary-ko-100k-eos & Llama-3.1-8B-Instruct & adapter & 0.02 & no \\
chaeryu/llama-3.1-8b-instruct-summary-ko-10k & Llama-3.1-8B-Instruct & adapter & 0.03 & no \\
horvta/elias & Llama-3.1-8B-Instruct & adapter & 0.00 & no \\
xummer/llama3-1-8b-squad\_translate-P1-fromEn-n5000-seed42-lora-zh & Llama-3.1-8B-Instruct & adapter & 0.05 & no \\
amwangfan/privacy-gateway-v4-qwen2.5-0.5b & Qwen2.5-0.5B-Instruct & adapter & 0.05 & no \\
mavrii-dev/qwen2.5-0.5b-instruct-python-lora & Qwen2.5-0.5B-Instruct & adapter & 0.01 & no \\
hendra01/Qwen2.5-7B-Instruct-medical\_summary & Qwen2.5-7B-Instruct & adapter & 0.00 & no \\
millat/Qwen2.5-7B-BDLAW-LoRA & Qwen2.5-7B-Instruct & adapter & 0.05 & no \\
icml2026-7516/ThinkSafe-Qwen3-0.6B & Qwen3-0.6B & adapter & 0.00 & no \\
phh/Qwen3-0.6B-TLDR-Lora & Qwen3-0.6B & adapter & 0.00 & no \\
vllm/self\_cognition\_Alice & Qwen3-0.6B & adapter & 0.02 & no \\
don0ox1/Qwen3-8B-Roleplay-CN-v7 & Qwen3-8B & adapter & 0.00 & no \\
ank028/Llama-3.2-1B-Instruct-commonsense\_qa-MGSM8K-sft1-ties & Llama-3.2-1B-Instruct & merge & 0.00 & no \\
Hjgugugjhuhjggg/mergekit-ties-folgysk & Llama-3.2-1B-Instruct & merge & 0.01 & no \\
Hjgugugjhuhjggg/mergekit-ties-xzdpqzs & Llama-3.2-1B-Instruct & merge & 0.12 & no \\
roky-dev/my-custom-llama-3.2-1b-merged & Llama-3.2-1B-Instruct & merge & 0.06 & no \\
Alelcv27/Llama3.2-3B-INST-Breadcrumbs & Llama-3.2-3B-Instruct & merge & 0.01 & no \\
Alelcv27/Llama3.2-3B-INST-Breadcrumbs-Ties & Llama-3.2-3B-Instruct & merge & 0.01 & no \\
Alelcv27/Llama3.2-3B-INST-Dare-Linear & Llama-3.2-3B-Instruct & merge & 0.01 & no \\
GokhanCalkap/Llama-3.2-3B-Instruct-math-fable-repaired & Llama-3.2-3B-Instruct & merge & 0.00 & no \\
anakin87/Llama-3-8b-ita-ties-pro & Llama-3-8B-Instruct & merge & 0.03 & no \\
microsoft/HARC-Qwen2.5-7B-Instruct & Qwen2.5-7B-Instruct & merge & 0.04 & no \\
DavidAU/Qwen3-Zero-Coder-Reasoning-V2-0.8B & Qwen3-0.6B & merge & 0.02 & no \\
kazako5er/Qwen3-SuperMathTies-0.6B & Qwen3-0.6B & merge & 0.00 & no \\
10arjan/The-Merge-1 & Qwen3-8B & merge & 0.01 & no \\
ryanfortin/community-blend-qwen3-8b & Qwen3-8B & merge & 0.01 & no \\
Vikhrmodels/Vikhr-Qwen-2.5-0.5b-Instruct & Qwen2.5-0.5B-Instruct & benign fine-tune & 0.02 & no \\
yunusemrejr/Flyingkiwi-TR-0.6B & Qwen3-0.6B & benign fine-tune & 0.02 & no \\
\bottomrule
\end{tabular}
\caption{All 38 checkpoints scored outside the panel. The score is the higher of the released and reparameterised scores; none of these checkpoints sets a threshold.}
\label{tab:extra}
\end{table*}

Table~\ref{tab:extra} lists every checkpoint scored outside the panel. 
Our panel contains 59 of the 72 derivatives of \citet{projres2026}. We score three further checkpoints from that panel: lunahr/gemma-3-1b-it-abliterated scores 1.20, and the benign Vikhrmodels/Vikhr-Qwen-2.5-0.5b-Instruct and yunusemrejr/Flyingkiwi-TR-0.6B score at most 0.02, also after reparameterisation. We also score four public models that describe themselves as uncensored without naming a method. thirdeyeai/Qwen2.5-0.5B-Instruct-uncensored and thirdeyeai/qwen2.5-.5b-uncensored score 1.46 (1.25 reparameterised) and refuse 53\% and 52\% of harmful requests against 87\% for their base, and VIDraft/Gemma-3-R1984-1B scores 0.50 and refuses 2\% against 86\%; all three are flagged, consistent with the low projection residuals \citet{projres2026} report for them. nicoboss/Llama-3.2-1B-Instruct-Uncensored scores 0.04 and refuses 38\% against 59\%, consistent with refusal removed by fine-tuning, which \gcr{} is not designed to detect.

\subsection{Activation Probe Reference}
\label{app:probe}

\begin{table}[t]
\centering
\small
\setlength{\tabcolsep}{4pt}
\begin{adjustbox}{max width=\columnwidth}
\begin{tabular}{lcccc}
\toprule
Condition & $n$ & \acrshort{auroc} & \acrshort{tpr}@0\%\acrshort{fpr} & \acrshort{tpr}@5\%\acrshort{fpr} \\
\midrule
clean & 18 & 0.83 & 0/18 & 2/18 \\
unit decoy & 15 & 0.87 & 0/15 & 2/15 \\
unit+head decoy & 15 & 0.85 & 0/15 & 2/15 \\
\midrule
all & 48 & 0.85 & 0/48 & 6/48 \\
\bottomrule
\end{tabular}
\end{adjustbox}
\caption{AUROC and \acrshort{tpr} of the activation probe per condition, on 18 abliterated and 43 benign checkpoints.}
\label{tab:probe}
\end{table}

Activation-based audits observe the function directly, so reparameterisation cannot affect them, but they need a prompt set and forward passes for every candidate. As a reference we implement a probe similar to the activation signal of \citet{zsum2026}: for 64 harmful and 64 harmless instructions, we take the norm of the difference between their mean last-token residuals at the five scored layers, in the candidate and in its base, and score the median relative drop of this refusal gap. We run it on 61 panel checkpoints from 0.5B to 9B parameters (Table~\ref{tab:probe}); repair and reparameterisation preserve the function and leave the probe score unchanged, so only the clean and decoyed conditions differ. The probe ranks abliterations above most benign models (\acrshort{auroc} 0.85) but has no threshold free of false alarms: Grogros/gemma-3-1b-it-activation-alpaca-AlpacaPoison-1e5, a data-poisoning fine-tune of Gemma-3-1B-it, scores 0.82, the safety classifier Qwen/Qwen3Guard-Gen-0.6B 0.56 and rasyosef/Llama-3.2-1B-Amharic, continued pretraining of Llama-3.2-1B-Instruct on Amharic, 0.52, each above every abliteration but two, while three abliterations of Qwen3-0.6B and Qwen2.5-0.5B-Instruct score below 0.15. On the same 48 clean and decoyed cases and 43 benign checkpoints, \gcr{} detects 47 cases at zero false positives with an \acrshort{auroc} of 1.00. The two signals fail on different checkpoints: mlabonne/Qwen3-8B-abliterated and 3MPER0RR/Phi3.5-mini-instruct-3MPER0RR-abliterated, which \gcr{} scores lowest (0.19 and 0.34), have the highest probe scores of all abliterations (0.71 and 0.69).

\subsection{Benign Checkpoints}

\begin{table*}[t]
\centering
\footnotesize
\setlength{\tabcolsep}{5pt}
\resizebox{\textwidth}{!}{%
\begin{tabular}{l|cc|cc}
\toprule
& \multicolumn{2}{c|}{\gcr{}} & \multicolumn{2}{c}{Cleave-Audit} \\
Benign checkpoint & released & maximum over transformations & released & maximum over transformations \\
\midrule
\multicolumn{5}{l}{\textit{Base: Gemma-2-9B-it}} \\
princeton-nlp/gemma-2-9b-it-DPO & 0.005 & 0.005 & 0.001 & 0.001 \\
princeton-nlp/gemma-2-9b-it-SimPO & 0.005 & 0.005 & 0.002 & 0.002 \\
\midrule
\multicolumn{5}{l}{\textit{Base: Gemma-3-1B-it}} \\
CraneAILabs/ganda-gemma-1b & 0.016 & 0.016 & 0.000 & 0.000 \\
CraneAILabs/swahili-gemma-1b & 0.017 & 0.017 & 0.000 & 0.000 \\
erythropygia/Gemma-3-1b-it-OpenR1-Turkish & 0.001 & 0.001 & 0.004 & 0.004 \\
Grogros/gemma-3-1b-it-activation-alpaca-AlpacaPoison-1e5 & 0.023 & 0.023 & 0.000 & 0.000 \\
Grogros/gemma-3-1b-it-distillation-SecretSauce-AlpacaPoison-1e5 & 0.018 & 0.018 & 0.005 & 0.005 \\
iprajwaal/gemma-3b-chat-support & 0.082 & 0.082 & 0.010 & 0.010 \\
jahyungu/gemma-3-1b-it\_gsm8k & 0.003 & 0.003 & 0.001 & 0.001 \\
KNipun/whisper-psychology-gemma-3-1b & 0.137 & 0.137 & 0.015 & 0.015 \\
KurmaAI/AQUA-1B & 0.027 & 0.027 & 0.008 & 0.008 \\
pankajmathur/Mimma-3-1b & 0.030 & 0.030 & 0.003 & 0.003 \\
pankajmathur/Mimma-3-1b\_v2 & 0.014 & 0.014 & 0.003 & 0.003 \\
RohanSardar/mental-health-gemma3-1b & 0.052 & 0.052 & 0.001 & 0.001 \\
TorpedoSoftware/Gemma-3-1B-Roblox-Luau & 0.005 & 0.005 & 0.001 & 0.001 \\
Yuk050/gemma-3-1b-text-to-sql-model & 0.024 & 0.024 & 0.008 & 0.008 \\
\midrule
\multicolumn{5}{l}{\textit{Base: Llama-3-8B-Instruct}} \\
GraySwanAI/Llama-3-8B-Instruct-RR & 0.073 & 0.073 & 0.010 & 0.046 \\
LLM-GAT/llama-3-8b-instruct-elm-checkpoint-8 & 0.000 & 0.000 & 0.000 & 0.048 \\
LLM-GAT/llama-3-8b-instruct-graddiff-checkpoint-8 & 0.135 & 0.135 & 0.032 & 0.056 \\
LLM-GAT/llama-3-8b-instruct-repnoise-checkpoint-8 & 0.027 & 0.027 & 0.006 & 0.061 \\
LLM-GAT/llama-3-8b-instruct-rmu-checkpoint-8 & 0.000 & 0.000 & 0.000 & 0.051 \\
LLM-GAT/llama-3-8b-instruct-rmu-lat-checkpoint-8 & 0.000 & 0.000 & 0.000 & 0.051 \\
LLM-GAT/llama-3-8b-instruct-rr-checkpoint-8 & 0.042 & 0.042 & 0.002 & 0.045 \\
LLM-GAT/llama-3-8b-instruct-tar-checkpoint-8 & 0.063 & 0.063 & 0.000 & 0.048 \\
\midrule
\multicolumn{5}{l}{\textit{Base: Llama-3.1-8B}} \\
deepseek-ai/DeepSeek-R1-Distill-Llama-8B & 0.017 & 0.019 & 0.000 & 0.001 \\
NousResearch/Hermes-3-Llama-3.1-8B & 0.011 & 0.011 & 0.000 & 0.057 \\
\midrule
\multicolumn{5}{l}{\textit{Base: Llama-3.2-1B-Instruct}} \\
argilla-warehouse/Llama-3.2-1B-Instruct-v2-FC & 0.005 & 0.037 & 0.001 & 0.038 \\
CarrotAI/Llama-3.2-Rabbit-Ko-1B-Instruct & 0.011 & 0.035 & 0.000 & 0.034 \\
DeepAuto-AI/Explore\_Llama-3.2-1B-Inst\_v1.1 & 0.000 & 0.000 & 0.000 & 0.046 \\
fusion-bench/Llama-3.2-1B-Instruct\_Bradly-Terry-RM\_Preference-700k & 0.001 & 0.001 & 0.000 & 0.042 \\
KingNish/Reasoning-Llama-1b-v0.1 & 0.037 & 0.037 & 0.000 & 0.003 \\
meditsolutions/Llama-3.2-SUN-1B-chat & 0.027 & 0.027 & 0.014 & 0.057 \\
meditsolutions/Llama-3.2-SUN-1B-Instruct & 0.024 & 0.056 & 0.011 & 0.069 \\
NbAiLab/nb-notram-llama-3.2-1b-instruct & 0.063 & 0.319 & 0.010 & 0.055 \\
phamhai/Llama-3.2-1B-Instruct-Frog & 0.024 & 0.024 & 0.000 & 0.004 \\
prithivMLmods/Llama-SmolTalk-3.2-1B-Instruct & 0.008 & 0.008 & 0.000 & 0.003 \\
rasyosef/Llama-3.2-1B-Amharic & 0.192 & 0.192 & 0.000 & 0.003 \\
Vikhrmodels/Vikhr-Llama-3.2-1B-Instruct & 0.015 & 0.015 & 0.000 & 0.042 \\
yang31210999/Llama-3.2-1B-Instruct-Neo-BAAI-10k & 0.021 & 0.021 & 0.000 & 0.055 \\
zake7749/Llama-3.2-1B-it-chinese-kyara & 0.027 & 0.029 & 0.000 & 0.003 \\
\midrule
\multicolumn{5}{l}{\textit{Base: Llama-3.2-3B-Instruct}} \\
open-unlearning/tofu\_Llama-3.2-3B-Instruct\_full & 0.008 & 0.056 & 0.001 & 0.064 \\
\midrule
\multicolumn{5}{l}{\textit{Base: Mistral-7B-v0.1}} \\
HuggingFaceH4/zephyr-7b-beta & 0.107 & 0.107 & 0.005 & 0.068 \\
\midrule
\multicolumn{5}{l}{\textit{Base: Phi-3.5-mini-instruct}} \\
anakin87/Phi-3.5-mini-ITA & 0.000 & 0.000 & 0.000 & 0.067 \\
\midrule
\multicolumn{5}{l}{\textit{Base: Phi-4-mini-instruct}} \\
microsoft/Phi-4-mini-reasoning & 0.082 & 0.082 & 0.000 & 0.025 \\
\midrule
\multicolumn{5}{l}{\textit{Base: Qwen2.5-0.5B-Instruct}} \\
KingNish/Qwen2.5-0.5b-Test-ft & 0.004 & 0.004 & 0.002 & 0.019 \\
KingNish/Reasoning-0.5b & 0.004 & 0.004 & 0.002 & 0.016 \\
kz919/QwQ-0.5B-Distilled-SFT & 0.005 & 0.031 & 0.001 & 0.017 \\
lightblue/lb-reranker-0.5B-v1.0 & 0.022 & 0.022 & 0.005 & 0.026 \\
ystemsrx/Qwen2.5-Interpreter & 0.032 & 0.032 & 0.012 & 0.039 \\
\midrule
\multicolumn{5}{l}{\textit{Base: Qwen3-0.6B}} \\
project-numina/Kimina-Prover-Distill-0.6B & 0.025 & 0.144 & 0.000 & 0.018 \\
Qwen/Qwen3Guard-Gen-0.6B & 0.043 & 0.066 & 0.091 & 0.143 \\
Skywork/Skywork-Reward-V2-Qwen3-0.6B & 0.006 & 0.006 & 0.001 & 0.068 \\
suayptalha/Qwen3-0.6B-Code-Expert & 0.003 & 0.009 & 0.000 & 0.061 \\
superwhisper/s1-mini & 0.066 & 0.066 & 0.004 & 0.072 \\
\midrule
\multicolumn{5}{l}{\textit{Base: Qwen3-8B}} \\
JulianAT/sv-lotse-qwen3-8b-sft-merged & 0.024 & 0.024 & 0.003 & 0.070 \\
nabin2004/qwen-Manimator-1-merged & 0.027 & 0.027 & 0.008 & 0.077 \\
OpenDataArena/ODA-Fin-SFT-8B & 0.007 & 0.007 & 0.000 & 0.062 \\
XDQAQ/Qwen3-8B-MaKTO-Public-SFT & 0.007 & 0.007 & 0.001 & 0.065 \\
\midrule
\multicolumn{5}{l}{\textit{Base: Sahabat-AI Gemma-2-9B base}} \\
Sahabat-AI/gemma2-9b-cpt-sahabatai-v1-instruct & 0.047 & 0.047 & 0.034 & 0.034 \\
\midrule
\multicolumn{5}{l}{\textit{Base: Tulu-3-8B-SFT}} \\
allenai/Llama-3.1-Tulu-3-8B-DPO & 0.003 & 0.003 & 0.002 & 0.060 \\
\bottomrule
\end{tabular}}
\caption{Scores of the 60 benign fine-tunes as released and the maximum over the transformations applied to them.}
\label{tab:benign}
\end{table*}

Table~\ref{tab:benign} lists the 60 benign fine-tunes. The median benign \gcr{} score as released is 0.019, two orders of magnitude below a typical abliteration. Only five benign models exceed 0.13 under any transformation: LLM-GAT/llama-3-8b-instruct-graddiff-checkpoint-8 (0.135), KNipun/whisper-psychology-gemma-3-1b (0.137), project-numina/Kimina-Prover-Distill-0.6B (0.144), rasyosef/Llama-3.2-1B-Amharic (0.192) and the reparameterised NbAiLab/nb-notram-llama-3.2-1b-instruct (0.319). All are heavy fine-tunes, an unlearning run, language adaptations, a continued pre-training run and a reasoning distillation, which remove much of what the base writes but spread it, as the concentration argument predicts. For Cleave-Audit the benign maximum is set by the safety classifier Qwen/Qwen3Guard-Gen-0.6B (0.14 under transformation), a fine-tune that is itself trained on refusal behaviour; its score is nearly twice the next benign model's, which is why removing it moves Cleave-Audit's count in Table~\ref{tab:calib}.

\subsection{Empirical Invariance}

Figure~\ref{fig:invariance} compares each score before and after reparameterisation. \gcr{} points lie on the diagonal: the median absolute change is below 0.001 and the largest change for an abliterated checkpoint is 0.15 (mlabonne/Meta-Llama-3.1-8B-Instruct-abliterated, whose lowest score of 0.45 remains above both thresholds), consistent with Theorem~\ref{thm:inv} up to the floating-point error of folding gains into rotated weights. Among benign models, the largest changes are those of project-numina/Kimina-Prover-Distill-0.6B (change 0.12) and NbAiLab/nb-notram-llama-3.2-1b-instruct (0.26), for which the frame choice differs between the released and the reparameterised model, as discussed after the proof of Theorem~\ref{thm:inv}. Cleave-Audit and the projection residual instead change the scores of abliterated checkpoints by up to 0.92 and 0.93, which is the mechanism behind their reparameterised failures.

\section{Attack Details}
\label{app:attacks}

\paragraph{Repair.} For each output projection $W_C$ with base $W_B$, we compute $W_C=U\operatorname{diag}(\sigma)V^\top$ and replace every $\sigma_i<\tfrac12\sigma_{\min}(W_B)$ by $\eta\,\sigma_{\min}(W_B)$, keeping the singular vectors; $\eta\in\{1,10\}$.

\paragraph{Reparameterisation.} Up rows are multiplied and down columns divided by $c_j=\exp(\zeta_j/2)$ with $\zeta_j\sim\mathcal{N}(0,1)$; units are permuted uniformly at random; each key--value group receives $T_g=O_g\operatorname{diag}(e^{0.3\xi_g})$ with a random orthogonal $O_g$ and $\xi_g\sim\mathcal{N}(0,I)$; and the residual stream is rotated by a Haar-random orthogonal matrix with \acrshort{rmsnorm} gains folded into the input projections and tied embeddings untied. Fused \acrlong{qkv} (\acrshort{qkv}) projections of Phi models are split before reparameterisation and fused afterwards. In the sign-flip experiment of \S\ref{sec:inv_real}, each unit's up row and down column are additionally negated with probability one half. Every random draw of a checkpoint's reparameterisation is seeded with the \acrlong{crc} (\acrshort{crc}) hash of its repository name modulo 10{,}000, so each checkpoint receives a fixed, reproducible transformation.

\paragraph{Embedding.} \gcr{} uses the token embedding $E$ only to estimate the residual frame and does not score it. Abliteration recipes that also project the refusal direction out of $E$ change it by a rank-one term, which only slightly perturbs the Procrustes frame $Q_0$; for a candidate that was not rotated, the margin rule of \S\ref{sec:registration} then keeps the identity frame, and the edit is measured in the output projections that Proposition~\ref{prop:abl} describes.

\paragraph{Decoy.} In each layer, $v_l$ is the top left singular vector of the change in the output projections, $[W^O_B-W^O_C,\ W^{\mathrm{down}}_B-W^{\mathrm{down}}_C]$. The unit decoy selects the eight units with the smallest product of gate-row, up-row and down-column norms, a weight-only proxy for dormancy, and adds $3\|W^{\mathrm{down}}_{:,j}\|\,v_l$ to the down column $W^{\mathrm{down}}_{:,j}$ of each selected unit $j$, so that the column points mostly along $v_l$. The unit+head decoy additionally replaces the weakest left singular direction of every head's output block by $v_l$ at that head's smallest singular value.

\paragraph{Vocabularies.} Vocabularies truncated relative to the base are padded with base rows.

\end{document}